\documentclass[10pt]{article}
\usepackage[utf8]{inputenc}
\usepackage[T1]{fontenc}
\usepackage{microtype}
\usepackage{enumitem}
\usepackage{pifont}

\usepackage[table]{xcolor}
\usepackage[preprint]{tmlr}
\usepackage{hyperref}
\hypersetup{hidelinks}
\usepackage{inconsolata}

\usepackage{graphicx}
\definecolor{tableheadcolor}{RGB}{181,82,62}
\usepackage{amsmath}
\usepackage{amssymb}
\usepackage{booktabs}
\usepackage{array}
\usepackage{makecell}
\usepackage{float}
\usepackage{caption}
\usepackage{placeins}

\newcommand{\up}{\ensuremath{\uparrow}}
\newcommand{\down}{\ensuremath{\downarrow}}
\newcommand{\leader}[1]{\par\smallskip\noindent$\blacktriangleright$~\textbf{#1}\quad}
\newcounter{obscnt}
\newcommand{\obs}[2][]{%
  \par\smallskip\noindent
  \refstepcounter{obscnt}%
  \ifx\\#1\\\else\label{#1}\fi
  \textit{\textbf{Observation \theobscnt: #2.}}\quad}

\title{A Multifaceted Evaluation Protocol for Training-Free Open-Vocabulary Segmentation}
\author{\name Tianyi Chen\thanks{These authors contributed equally.} \email tchen523@wisc.edu \\
\addr University of Wisconsin--Madison
\AND
\name Leqian Cheng\footnotemark[1] \email lcheng89@wisc.edu \\
\addr University of Wisconsin--Madison
\AND
\name Jingwen Qian \email jqian67@wisc.edu \\
\addr University of Wisconsin--Madison
\AND
\name Hang Zhou\thanks{Corresponding authors.} \email hzh@unc.edu \\
\addr The University of North Carolina at Chapel Hill
\AND
\name Xiao Luo\footnotemark[2] \email xiao.luo@wisc.edu \\
\addr University of Wisconsin--Madison}

\begin{document}
\maketitle

\begin{abstract}
Training-free open-vocabulary segmentation aims to localize image regions according to category names at inference time without fine-tuning pre-trained neural networks. Existing benchmarks typically summarize performance using mean intersection-over-union (mIoU) over compact vocabularies, leaving performance under vocabulary ambiguity and cross-target variation insufficiently characterized. They also offer little qualitative analysis of potential failure cases. To address these limitations, we propose a benchmark for training-free open-vocabulary segmentation that jointly evaluates the effectiveness, robustness, cross-dataset performance under documented native configurations, and efficiency. CorrCLIP achieves the highest mean mIoU among the evaluated training-free methods on the four compact targets. FreeDA scores above the other three methods that refine dense maps with vision foundation models. Training-free approaches are generally sensitive to vocabulary ambiguity, and their averaged accuracy can hide large drops on individual evaluation targets. We also analyze efficiency and characterize distinct failure modes with qualitative examples. The benchmark and source code are available at \url{https://github.com/Ricardo-ChenTY/TF-OVS}.

\end{abstract}

\section{Introduction}
\label{sec:introduction}

Open-vocabulary segmentation (OVS) extends semantic segmentation beyond a label space fixed during training~\citep{wang2026rethinking,li2026exploring}. In practical deployments, the categories of interest often depend on the application and may be rare or fine-grained. A useful segmenter should therefore take category names at test time and assign them to image regions or pixels without retraining for every new vocabulary. Foundation models make this goal realistic by providing two complementary priors. Vision-language models\ (VLMs) such as CLIP and SigLIP provide transferable image--text alignment~\citep{radford2021learning,zhai2023sigmoid}, while self-supervised and promptable vision models such as DINOv2, SAM, and SAM2 provide dense visual features and class-agnostic spatial priors~\citep{oquab2023dinov2,kirillov2023segment,ravi2025sam}. These priors have enabled OVS pipelines that range from dense image--text matching to VFM-assisted refinement and proposal-level naming.

Training-free approaches have attracted increasing research interest. Typically, a training-free OVS recipe composes frozen, publicly available foundation models at inference time, avoiding the cost of target-specific fine-tuning or annotation collection for every new deployment. Frozen model components support new candidate vocabularies without additional training. Measuring this benefit fairly requires a strict evaluation protocol. Small inference choices such as prompt templates, background handling and score normalization can strongly affect the final prediction. Tuning these choices using target annotations would introduce target supervision.

Despite recent progress, existing OVS benchmarks and evaluation studies~\citep{huang2025revisit,wei2023ov,zhao2026open} remain insufficient for realistic training-free evaluation in two respects. First, they mainly report results on compact and familiar label spaces, such as VOC-20, PASCAL Context-59, and ADE-150. These settings measure basic segmentation effectiveness. They leave open whether training-free predictions remain reliable as candidate vocabularies grow or as the target dataset changes. Second, most evaluations rely on aggregate metrics such as mIoU, which cannot explain whether errors come from missing the target region, assigning the wrong category name to a plausible mask or leaving valid classes uncovered. This motivates our benchmark to evaluate harder vocabulary and target settings while exposing the underlying failure modes. We formulate training-free open-vocabulary segmentation as an evaluation problem and introduce a unified protocol that characterizes method behavior across diverse vocabulary, dataset, and computational settings. Our protocol restricts methods to frozen public models, disclosed native inference settings for each target, and the specified candidate names. Target-specific tuning, target masks, closed APIs, and generative test-time label selection are excluded, as detailed in Section~\ref{sec:training-free-setting}. To make heterogeneous methods comparable, the benchmark adopts a unified semantic mask-category output contract, converting dense-score predictions and proposal-based predictions into the same prediction format before evaluation.

The benchmark covers four deployment-relevant scenarios as follows. \ding{182} \textbf{\textit{E1 Compact-vocabulary effectiveness}} evaluates whether training-free methods produce useful semantic masks on standard compact label spaces. \ding{183} \textbf{\textit{E2 Large-vocabulary robustness}} tests whether compact-vocabulary success survives expanded and more ambiguous candidate label spaces, such as Context-59 to Context-459 and ADE-150 to ADE-847. \ding{184} \textbf{\textit{E3 Cross-dataset performance}} reports variation across semantic targets under each method's disclosed native configurations. \ding{185} \textbf{\textit{E4 Practical efficiency}} records deployment cost, including runtime, memory, model calls and offline or stage-level overhead. Across E1--E3, mIoU is the primary metric whenever comparable semantic ground truth is available, while E4 reports cost separately. Diagnostic readouts explain failures and are not used for ranking. Across these events, we find that compact-vocabulary accuracy does not fully characterize large-vocabulary performance, cross-target variation or efficiency behavior. Quality-cost comparisons also depend on the evaluated inference configuration.

Our contributions are summarized as follows.
\begin{itemize}[leftmargin=2em,itemsep=3pt,topsep=2pt,label={}]
\item[\ding{192}] \textbf{Benchmark Construction.} We construct a fixed-protocol benchmark for training-free open-vocabulary segmentation comprising four evaluation scenarios that cover effectiveness, robustness, cross-dataset performance and efficiency. A unified output adapter makes dense-score and proposal-based predictions directly comparable.

\item[\ding{193}] \textbf{Diagnostic Analysis.} Our experiments show that strong compact-vocabulary mIoU can greatly overestimate open-vocabulary reliability. Under vocabulary expansion, even the strongest training-free methods leave many classes at zero IoU. Our diagnostics also show that below-threshold spatial matching and incorrect category assignments each account for a large share of common ground-truth (GT) units.

\item[\ding{194}] \textbf{Reporting Guidance.} Our experiments show that quality and cost must be interpreted jointly for each inference configuration. We therefore advocate reporting accuracy, robustness, failure diagnostics, and efficiency together for training-free segmentation, since a single compact-vocabulary score hides most of this evidence.
\end{itemize}

\section{Related Work}

\subsection{Open-Vocabulary Segmentation }

Open-vocabulary segmentation (OVS) labels image regions with category names drawn from an open candidate set, without committing to a fixed closed-set taxonomy~\citep{li2023open}. A large body of work addresses this problem by training dedicated segmentation models or text-conditioned modules. LSeg~\citep{li2022language}, DenseCLIP~\citep{rao2022denseclip}, and CLIPSeg~\citep{luddecke2022image} align dense visual features with language embeddings. GroupViT~\citep{xu2022groupvit} learns text-supervised groupings. ZegFormer~\citep{ding2022decoupling} decouples mask generation from open-vocabulary classification, whereas ZegCLIP~\citep{zhou2023zegclip} adapts CLIP to one-stage dense text--patch matching. OpenSeg~\citep{ghiasi2022scaling} enlarges the label space using image-level supervision. Evaluation has largely relied on compact semantic benchmarks, reporting mIoU on VOC-20, PASCAL Context-59, or ADE-150. These compact scores capture only part of the setting, since a method can rank highly on a short common candidate list yet degrade once the vocabulary grows to hundreds of fine-grained or ambiguous classes. Recent evaluation-oriented studies examine this gap from complementary angles. \citet{huang2025revisit} ask whether standard protocols reflect open-set behavior. \citet{wei2023ov} show through part-level segmentation that finer granularity entangles localization and naming. \citet{zhao2026open} separate category transfer from domain transfer. Our work shares this evaluation focus and targets the training-free setting. \citet{zhou2025rethinking} introduce similarity-aware Open mIoU, Open AP, and Open PQ. Mask-wise matching~\citep{huang2025revisit} and panoptic quality~\citep{kirillov2019panoptic} also examine segment correspondence. Our protocol combines official-class mIoU with controlled candidate expansion, common-GT error counts, and configuration-specific cost reporting.

\subsection{Training-Free Dense Inference }

A growing body of work produces dense predictions without training a segmentation head, matching
frozen image features against the text embeddings of candidate categories at each spatial location~\citep{zhou2022extract,wang2024sclip,lan2024proxyclip}.
The benchmark distinguishes four families. \emph{Dense CLIP-editing} methods reshape frozen attention or intermediate
features to sharpen spatial alignment without any
training~\citep{zhou2022extract,wysoczanska2024clip,wang2024sclip,hajimiri2025pay,shao2024explore,bai2025self,yang2025resclip}.
\emph{VFM-assisted} methods inject spatial priors from frozen foundation models such as SAM, SAM2,
DINOv2, and GroundingDINO~\citep{kirillov2023segment,ravi2025sam,oquab2023dinov2,liu2024grounding} through proxy
attention, patch correlation or object-context
cues~\citep{lan2024proxyclip,zhang2025corrclip,shi2025harnessing,kim2025distilling}. \emph{Proposal-based} methods
assign category names to class-agnostic regions with a frozen VLM such as CLIP or
SigLIP~\citep{radford2021learning,zhai2023sigmoid}. \emph{Diffusion-prototype} methods such as FreeDA~\citep{barsellotti2024training} build category representations from generated images. These approaches share the training-free setting, in which the backbone remains
frozen and the candidate names are supplied at inference time. They differ mainly in how their raw outputs
are post-processed before scoring, and this step alone has a large effect on the reported numbers.
Stronger spatial priors raise the localization ceiling. Semantic assignment, however, remains a separate bottleneck once the vocabulary contains near-synonyms and fine-grained labels. Two limitations of existing evaluation practices motivate our benchmark. First, vocabulary robustness is rarely evaluated. Most methods report results mainly on compact vocabularies~\citep{wang2024sclip,hajimiri2025pay,bai2025self}, and heterogeneous post-processing makes the reported numbers hard to compare. It therefore remains unclear whether the gains persist once the vocabulary becomes larger and more ambiguous. Second, the underlying failure modes remain unclear. Aggregate mIoU mixes localization and naming errors and does not show which classes receive zero correct overlap.

\section{Evaluation}
\label{sec:evaluation}

Appendix~\ref{app:terminology} summarizes the terminology used throughout the paper. A target is an evaluation dataset together with its annotations and class-name list.
A single compact-vocabulary mIoU cannot tell apart the failure modes described in Section~\ref{sec:introduction}. We therefore define a fixed-protocol evaluation in which every protocol choice, from the output adapter to the diagnostic readouts, is fixed before target evaluation.
The benchmark separates four evaluation questions.
E1 measures compact-vocabulary effectiveness, E2 measures large-vocabulary robustness, E3 describes cross-dataset performance, and E4 reports practical cost.
E1--E3 use mIoU as the primary semantic metric whenever semantic ground truth is available, complemented by diagnostic metrics that characterize failure sources.

\begin{figure}[t]
    \centering
    \includegraphics[width=\linewidth]{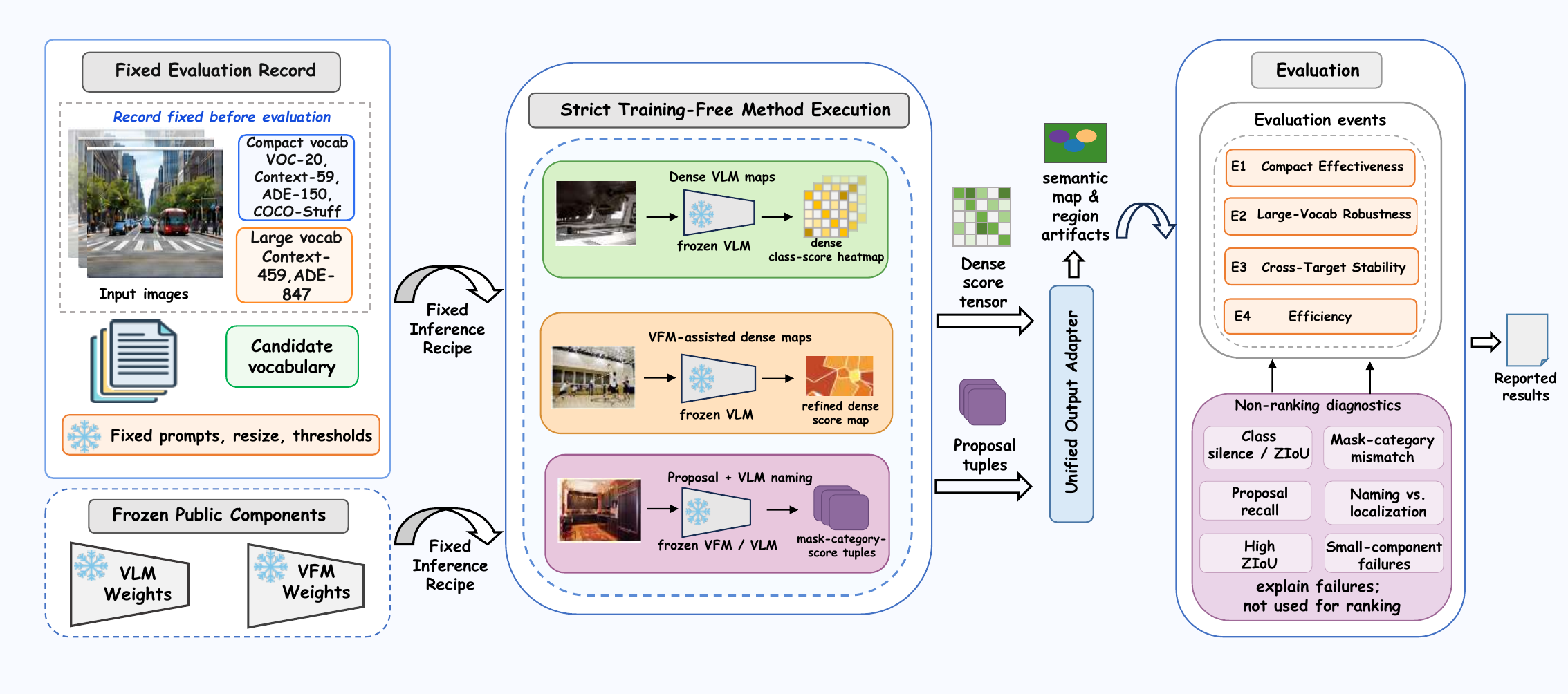}
    \caption{Training-free evaluation workflow, illustrating representative method execution paths and the unified semantic output interface.}
    \label{fig:tf-ovs-workflow}
    \vspace{-4mm}
\end{figure}

Figure~\ref{fig:tf-ovs-workflow} summarizes the evaluation workflow.
We establish a fixed evaluation record before running each method.
It stores the input images, the candidate vocabularies in both compact and large versions, the fixed prompts and resizing rules, the thresholds and the frozen public VLM and VFM weights.
Each method is then checked against the training-free eligibility rule and run under its disclosed native configuration for each target, using only its required frozen components.
The figure illustrates dense VLM maps, VFM-assisted dense maps, and proposal-based VLM naming. The benchmark also includes diffusion-derived prototypes, represented by FreeDA.
Their dense score tensors and mask-category-score tuples are converted by a unified output adapter into a common semantic map and region artifacts.
These unified outputs are scored across the four evaluation events to produce the reported results.
A set of non-ranking diagnostics records zero-IoU classes (ZIoU), common-GT match categories, same-image semantic groups, and small-component failures.

\subsection{Task and Protocol}
\label{sec:task-output-contract}
\label{sec:training-free-setting}

Given an image $I$ and a candidate vocabulary
$\mathcal{C}=\{c_1,\ldots,c_C\}$, an open-vocabulary segmentation method predicts a semantic
label for each evaluated pixel, or an ignored label or a background label when the dataset protocol requires
one. We treat each image-vocabulary pair as a fixed evaluation record, which makes comparisons across training-free pipelines reproducible. The benchmark uses semantic segmentation targets as its main comparable interface, since they
provide dense annotations, official class identities, paired compact and large vocabularies and a
standard mIoU metric. This choice does not restrict the benchmark to methods originally
proposed under a single task name.

The benchmark supports two native output formats. Dense-map methods return per-pixel or per-patch
class scores $S\in\mathbb{R}^{H\times W\times C}$, which are converted to a semantic prediction by
\begin{equation}
    \hat{y}_p = \arg\max_{c\in\mathcal{C}} S_{p,c},
\end{equation}
after fixed resizing, interpolation and ignore label handling. Proposal-based methods return a
set of mask-category-score tuples
\begin{equation}
    \mathcal{P}=\{(\hat{M}_k,\hat{y}_k,\hat{s}_k)\}_{k=1}^{K},
\end{equation}
where $\hat{M}_k$ is a predicted binary region, $\hat{y}_k\in\mathcal{C}$ is the assigned category,
and $\hat{s}_k$ is the confidence, similarity or ranking score. These tuples are converted into a
dense semantic map with one fixed overlap-resolution rule before computing semantic metrics. All methods within the same family use a common, pre-specified output adapter, with no post-hoc dataset-specific corrections. For each evaluated method, we also document its prompt template, resize and crop settings, thresholds and post-processing. This record identifies each evaluated configuration. SCLIP, NACLIP, ResCLIP, Trident, CASS, and FreeDA use dataset-specific released settings on the four compact targets. Appendix Table~\ref{tab:native-settings} lists the varying parameters. E3 summarizes these native configurations. In the fixed-GT expansion, each target's recipe stays unchanged as candidate names are added.

Training-free eligibility is a defining requirement of our benchmark. Methods are limited to frozen public models,
disclosed native inference settings, and the candidate category names specified by the protocol. The frozen
models here include backbones, proposal networks and text encoders. No prompt, threshold, adapter or post-processing choice may be tuned on the benchmark GT masks, labels or validation scores. Methods must also not rely on closed APIs or inference-time generative multimodal large language model (MLLM) selections that dynamically alter predicted categories or masks. Methods that incorporate components outside our strict training-free definition, such as semantic-segmentation-trained weights or target supervision, are reported as separate reference baselines. This separation preserves the training-free evaluation setting while contextualizing its performance against trained segmentation baselines.

\subsection{Compared Methods}
\label{sec:compared-methods}

The benchmark organizes rows by method family so that heterogeneous outputs
remain comparable under the common semantic contract of
Section~\ref{sec:task-output-contract}. \emph{Dense CLIP and VLM rows} convert
frozen image-text similarity into pixel-level or patch-level class scores. The
reported snapshot includes MaskCLIP~\citep{zhou2022extract}, its MaskCLIP-Attn and
MaskCLIP-Attn-Slide variants, SCLIP~\citep{wang2024sclip}, NACLIP~\citep{hajimiri2025pay},
CLIPtrase~\citep{shao2024explore}, SC-CLIP~\citep{bai2025self}, and
ResCLIP~\citep{yang2025resclip}. \emph{VFM-assisted dense rows}
(ProxyCLIP~\citep{lan2024proxyclip}, CorrCLIP~\citep{zhang2025corrclip},
Trident~\citep{shi2025harnessing}, CASS~\citep{kim2025distilling}) add spatial priors from
frozen vision foundation models and are reported separately, since their gains
may stem from stronger spatial evidence, independent of any improvement in open-vocabulary
naming. \emph{Diffusion- or prototype-based methods} (FreeDA~\citep{barsellotti2024training},
OVDiff style variants~\citep{karazija2024diffusion}) qualify as training-free only when their prototype construction and hyperparameters are fixed in advance and not tuned on target masks or validation. Otherwise they are
reported as references. \emph{Proposal-based methods}
(SAM automatic mask generation (SAM-AMG)~\citep{kirillov2023segment} or DINOv2~\citep{oquab2023dinov2}+SAM proposals named by
CLIP~\citep{radford2021learning} or SigLIP~\citep{zhai2023sigmoid}) are kept separate from dense-map methods
because a strong proposal module can improve localization without solving
semantic assignment. \emph{Trained models} such as OVSeg~\citep{liang2023open},
ODISE~\citep{xu2023open}, CAT-Seg~\citep{cho2024cat} and
FC-CLIP~\citep{yu2023convolutions} fall outside the strict setting. SAN~\citep{xumd2023sideadapternetwork} is reported as a separate trained reference that contextualizes the performance scale. All rows are converted to the
common semantic format before evaluation. OVSS denotes open-vocabulary semantic segmentation. Table types CM, VM, DM, and PN denote dense CLIP edits, VFM-assisted maps, diffusion prototypes, and proposal naming, respectively. Mask-category consistency re-ranking
is treated as a diagnostic variant unless its rule is fully specified and fixed
beforehand.

\subsection{Datasets}
\label{sec:evaluation-datasets}

E1--E3 use established semantic segmentation targets including PASCAL VOC-20~\citep{everingham2010pascal}, PASCAL Context-59, PASCAL Context-459~\citep{mottaghi2014role}, ADE20K-150, ADE20K-847~\citep{zhou2017scene} and COCO-Stuff-171~\citep{caesar2018coco}. We call VOC-20, Context-59, ADE-150 and COCO-Stuff-171 the compact targets and Context-459 and ADE-847 the large targets. The compact targets use standard class-name lists with 20 to 171 classes, and the large targets use expanded lists with several hundred classes on the same images. VOC-20 serves as an object-centric reference because most labels correspond to foreground objects with relatively unambiguous names. PASCAL Context-59 and ADE20K-150 introduce broader scene-parsing categories that also cover stuff and background regions. COCO-Stuff-171 adds a stronger stuff component and tests whether a method can handle non-object regions such as road, sky and grass. We pair the compact and large versions of PASCAL Context and ADE20K to evaluate vocabulary robustness. Context-59 and ADE20K-150 measure performance under commonly reported compact vocabularies, whereas Context-459 and ADE20K-847 stress the same methods under much larger candidate sets with many rare and visually overlapping labels. Accordingly, we report compact mIoU together with large-vocabulary diagnostics such as ZIoU and MCMR. The main E1--E3 leaderboard focuses on general-purpose semantic segmentation targets. Domain-specific datasets such as Cityscapes~\citep{cordts2016cityscapes} lack the compact-to-large vocabulary pairing used in E2 and are therefore reserved for complementary stress-test extensions, avoiding an emphasis on a single driving domain in the primary evaluation suite.

\subsection{Metrics and Evaluation Details}
\label{sec:primary-metric}
\label{sec:evaluation-events}
\label{sec:large-vocab-diagnostics}
\label{sec:region level-diagnostics}
\label{sec:diagnostic-probes}

Per-class intersection-over-union (IoU) is $\mathrm{TP}/(\mathrm{TP}+\mathrm{FP}+\mathrm{FN})$, where TP, FP and FN count the true-positive, false-positive and false-negative valid pixels of that class. Mean IoU (mIoU)~\citep{long2015fully} averages classes with nonzero union~\citep{mmseg2020}. Mean and Worst are the arithmetic mean and minimum over the four compact targets. The native vocabulary difference $\Delta_{\mathrm{vocab}}$ averages the Context and ADE compact-to-large differences, reported with both absolute endpoints. Native vocabulary comparisons also involve changes in annotation taxonomy. The fixed-GT control expands the candidate vocabulary while preserving the ground-truth annotations. Zero-IoU class rate (ZIoU) is the fraction of union-supported classes with zero correct overlap. Zero IoU indicates the absence of correct overlap, regardless of whether the class is predicted.

Common-GT diagnostics use one unit $G$ for all valid pixels of one GT class in one image. Let $P_c$ contain the pixels assigned to candidate $c$ in the final semantic map. Each unit independently selects $c^*=\arg\max_c\mathrm{IoU}(G,P_c)$. Ties select the lowest candidate index. At IoU threshold $\tau$, $C_\tau$ counts correct-name matches, $W_\tau$ wrong-name matches, and $U_\tau$ units below threshold. Their total $N=C_\tau+W_\tau+U_\tau$ is shared across methods on each target. Coverage is $(C_\tau+W_\tau)/N$, and conditional mask-category mismatch rate (MCMR) is $W_\tau/(C_\tau+W_\tau)$, undefined when no units satisfy the matching threshold. Results are reported at IoU threshold 0.5, with 0.75 as a sensitivity analysis.

Component cIoU averages the best same-class connected-component IoU within declared size bins. Same-image thing and stuff scores apply standard mIoU to the two groups. Appendix~\ref{app:metric-definitions} gives the metric definitions and the protocol-specific matching rules. Those rules relate to earlier mask-wise matching~\citep{huang2025revisit}, while using final-map image--GT-class units.

\subsection{Recommended Evaluation Procedure}
\label{sec:recommended-protocol}
Based on the task definition and metrics above, we recommend the following four-step evaluation procedure for training-free open-vocabulary segmentation. The steps cover effectiveness, vocabulary robustness, diagnostic analysis and inference cost. First, declare images, GT IDs, valid pixels, candidate names, spatial extent and each target's inference configuration and report absolute per-target mIoU and compact Mean and Worst. Second, keep images, GT classes and the target recipe fixed while appending shared nested candidates and report the full curve, both endpoints, their difference and candidate seed. Third, report raw $C$, $W$ and $U$, their fractions over $N$, coverage and conditional MCMR on each native large target. Fourth, pair quality with online latency measured under the same configuration, with the timing settings in Appendix~\ref{app:efficiency-accounting}. ZIoU, same-image thing and stuff mIoU and component cIoU then serve as non-ranking diagnostics for the remaining failures. Appendix~\ref{app:protocol-readouts} gives a worked example and points to the full results for each step.

\begingroup
\setlength{\textfloatsep}{6pt plus 2pt minus 2pt}
\setlength{\intextsep}{6pt plus 2pt minus 2pt}
\setlength{\floatsep}{8pt plus 2pt minus 2pt}
\section{Experiments and Analysis}
\label{sec:experiments-analysis}

\subsection{E1 Effectiveness on Compact Vocabularies}
\label{sec:e1-compact}

\leader{Compact Vocabulary Effectiveness and Method Family Behavior.}
We compare representative training-free methods under compact vocabularies on four standard targets, VOC-20, Context-59, ADE-150 and COCO-Stuff-171. This setting follows standard evaluation practices and establishes a common reference point for E2 and E3. The evaluated methods come from all four families in Section~\ref{sec:compared-methods}. SAN provides a trained reference for comparison. All backbones stay frozen under their disclosed native configurations, and dense-score and proposal-based outputs pass through the unified mask-category contract before scoring. Table~\ref{tab:e1-effectiveness} reports the results.

In Tables~\ref{tab:e1-effectiveness} and~\ref{tab:e2-ambiguity}, bold and underlined scores mark the best and second-best training-free results within each family, respectively. Dataset-specific released settings follow Appendix Table~\ref{tab:native-settings}. CLIPtrase evaluates a 336-pixel center crop.

\begingroup
\begin{table}[!htbp]\centering\footnotesize
\caption{E1 compact-target mIoU (\%).}
\label{tab:e1-effectiveness}
\setlength{\tabcolsep}{3pt}\renewcommand{\arraystretch}{1.1}
\begin{tabular}{
>{\raggedright\arraybackslash}p{\dimexpr 0.24\linewidth-2\tabcolsep\relax}
>{\centering\arraybackslash}p{\dimexpr 0.075\linewidth-2\tabcolsep\relax}
>{\centering\arraybackslash}p{\dimexpr 0.09\linewidth-2\tabcolsep\relax}
>{\centering\arraybackslash}p{\dimexpr 0.11\linewidth-2\tabcolsep\relax}
>{\centering\arraybackslash}p{\dimexpr 0.095\linewidth-2\tabcolsep\relax}
>{\centering\arraybackslash}p{\dimexpr 0.12\linewidth-2\tabcolsep\relax}
>{\centering\arraybackslash}p{\dimexpr 0.07\linewidth-2\tabcolsep\relax}
>{\centering\arraybackslash}p{\dimexpr 0.07\linewidth-2\tabcolsep\relax}
>{\raggedright\arraybackslash}p{\dimexpr 0.13\linewidth-2\tabcolsep\relax}
}
\Xhline{1.2pt}
\rowcolor{tableheadcolor!20} \mbox{Method} & \mbox{Type} & \mbox{VOC-20\up} & \mbox{Context-59\up} & \mbox{ADE-150\up} & \mbox{COCO-Stuff\up} & \mbox{Mean\up} & \mbox{Worst\up}  & \mbox{Worst target} \\
\Xhline{1.2pt}
\rowcolor{white} \multicolumn{9}{l}{\textbf{Attention edited CLIP OVSS}} \\
\rowcolor{gray!10} MaskCLIP & CM & 37.79 & 8.15 & 1.88 & 4.35 & 13.04 & 1.88  & ADE-150 \\
\rowcolor{white} MaskCLIP-Attn & CM & 37.73 & 8.35 & 1.82 & 4.08 & 13.00 & 1.82  & ADE-150 \\
\rowcolor{gray!10} MaskCLIP-Attn-Slide & CM & 49.58 & 11.87 & 4.61 & 7.76 & 18.46 & 4.61  & ADE-150 \\
\rowcolor{white} SCLIP & CM & 77.47 & 34.14 & 16.46 & 22.86 & 37.73 & 16.46  & ADE-150 \\
\rowcolor{gray!10} NACLIP & CM & 77.98 & \underline{38.36} & \underline{19.12} & \underline{25.98} & \underline{40.36} & \underline{19.12}  & ADE-150 \\
\rowcolor{white} CLIPtrase & CM & 81.20 & 34.58 & 17.04 & 24.06 & 39.22 & 17.04  & ADE-150 \\
\rowcolor{gray!10} SC-CLIP & CM & \textbf{84.28} & \textbf{40.21} & \textbf{20.06} & \textbf{26.62} & \textbf{42.79} & \textbf{20.06}  & ADE-150 \\
\rowcolor{white} ResCLIP & CM & \underline{82.13} & 36.85 & 18.07 & 23.59 & 40.16 & 18.07  & ADE-150 \\
\Xhline{1.2pt}
\rowcolor{white} \multicolumn{9}{l}{\textbf{CLIP with vision foundation models}} \\
\rowcolor{gray!10} ProxyCLIP & VM & 81.64 & 39.31 & 19.59 & 26.68 & 41.80 & 19.59  & ADE-150 \\
\rowcolor{white} CorrCLIP & VM & \textbf{89.01} & \textbf{48.68} & \textbf{26.96} & \textbf{32.22} & \textbf{49.22} & \textbf{26.96}  & ADE-150 \\
\rowcolor{gray!10} Trident & VM & 83.70 & \underline{40.99} & \underline{20.91} & \underline{27.62} & 43.31 & \underline{20.91}  & ADE-150 \\
\rowcolor{white} CASS & VM & \underline{87.73} & 40.27 & 20.32 & 26.67 & \underline{43.75} & 20.32  & ADE-150 \\
\Xhline{1.2pt}
\rowcolor{white} \multicolumn{9}{l}{\textbf{Diffusion and reference based OVSS}} \\
\rowcolor{gray!10} FreeDA & DM & 86.19 & 43.42 & 23.19 & 28.80 & 45.40 & 23.19  & ADE-150 \\
\Xhline{1.2pt}
\rowcolor{white} \multicolumn{9}{l}{\textbf{Class agnostic proposals with VLM naming}} \\
\rowcolor{white} SAM-AMG + CLIP & PN & \underline{67.47} & 17.07 & 11.67 & 11.63 & 26.96 & 11.63  & COCO-Stuff \\
\rowcolor{gray!10} SAM-AMG + SigLIP & PN & \textbf{67.48} & \textbf{20.55} & \textbf{16.76} & \textbf{15.72} & \textbf{30.13} & \textbf{15.72}  & COCO-Stuff \\
\rowcolor{white} DINOv2 + SAM + CLIP & PN & 62.01 & 16.35 & 11.36 & 11.20 & 25.23 & 11.20  & COCO-Stuff \\
\rowcolor{gray!10} DINOv2 + SAM + SigLIP & PN & 62.14 & \underline{19.65} & \underline{16.46} & \underline{15.46} & \underline{28.43} & \underline{15.46}  & COCO-Stuff \\
\Xhline{1.2pt}
\rowcolor{white} \multicolumn{9}{l}{\textbf{Compact training based references}} \\
\rowcolor{white} SAN & Trained & 93.95 & 52.43 & 27.56 & 41.93 & 53.97 & 27.56  & ADE-150 \\
\Xhline{1.2pt}
\end{tabular}
\par\vspace{2pt}
\end{table}
\endgroup

\obs[obs:e1-useful]{CorrCLIP Leads the Evaluated Training-Free Methods on Compact Targets}
Average mIoU varies widely across the evaluated configurations. The MaskCLIP variants stay between 13.00 and 18.46, while SCLIP, NACLIP and SC-CLIP reach 37.73, 40.36 and 42.79. Adding a vision foundation model lifts the strongest methods further. CorrCLIP reaches 49.22, the highest four-target mean among the evaluated training-free methods, with 89.01 on VOC-20, 48.68 on Context-59, 26.96 on ADE-150 and 32.22 on COCO-Stuff-171. The diffusion-prototype method FreeDA follows at 45.40, ahead of the other three VFM-assisted methods, of which CASS scores highest at 43.75. In Table~\ref{tab:e1-effectiveness}, the four-target mean mIoU of CorrCLIP is 4.75 below that of the trained reference SAN, whereas MaskCLIP trails SAN by 40.93. Frozen vision-language features thus become usable for dense prediction once a stronger spatial prior sharpens the otherwise coarse CLIP attention, and compact-vocabulary effectiveness does not require target training.

\obs[obs:e1-incomplete]{Compact-Vocabulary Accuracy Alone Cannot Characterize Open-Vocabulary Reliability}
Compact-vocabulary evaluation identifies useful training-free methods, although it cannot certify open-vocabulary reliability. Besides CorrCLIP, even the mid-ranked methods approach or exceed 39 average mIoU under E1, so almost every recent method looks acceptable on this axis alone. This strong compact-vocabulary performance partly reflects the four targets themselves. Their short candidate lists are dominated by frequent, visually distinct categories, which suppresses the near-synonym and fine-grained competition that a large open vocabulary imposes. A method can score well here by resolving only the common classes, while its behavior on rare or ambiguous labels stays untested. We thus read compact mIoU as an initial effectiveness gate that a method must clear to be worth studying. E2 extends the evaluation to expanded candidate vocabularies to examine reliability beyond this gate.

\obs[obs:e1-objectness]{Proposal-Based Naming Performance Varies Across Semantic Targets}
Proposal naming performs best on object-centric VOC-20. SAM-AMG+CLIP obtains 67.47 there, compared with 17.07 on Context-59, 11.67 on ADE-150 and 11.63 on COCO-Stuff-171. CorrCLIP obtains 48.68 and 32.22 on Context-59 and COCO-Stuff-171. These semantic scores jointly reflect spatial coverage and category assignment. The common-GT audit in E2 examines their error composition.
Replacing CLIP with SigLIP improves mIoU on every compact target in both proposal pipelines, while their strongest and weakest targets remain unchanged. On Context, ADE and COCO, both proposal pipelines still trail the leading dense methods. The SigLIP gain is consistent across targets, yet it is too small to close this gap on scene-oriented data.

\begingroup
\begin{table}[!htbp]\centering\footnotesize
\caption{E2 native-vocabulary mIoU, ZIoU and category ambiguity.}
\label{tab:e2-ambiguity}
\setlength{\tabcolsep}{2pt}\renewcommand{\arraystretch}{1.15}
\begin{tabular}{
>{\raggedright\arraybackslash}p{\dimexpr 0.220\linewidth-2\tabcolsep\relax}
>{\centering\arraybackslash}p{\dimexpr 0.076\linewidth-2\tabcolsep\relax}
>{\centering\arraybackslash}p{\dimexpr 0.088\linewidth-2\tabcolsep\relax}
>{\centering\arraybackslash}p{\dimexpr 0.104\linewidth-2\tabcolsep\relax}
>{\centering\arraybackslash}p{\dimexpr 0.092\linewidth-2\tabcolsep\relax}
>{\centering\arraybackslash}p{\dimexpr 0.096\linewidth-2\tabcolsep\relax}
>{\centering\arraybackslash}p{\dimexpr 0.112\linewidth-2\tabcolsep\relax}
>{\centering\arraybackslash}p{\dimexpr 0.070\linewidth-2\tabcolsep\relax}
>{\centering\arraybackslash}p{\dimexpr 0.142\linewidth-2\tabcolsep\relax}
}
\Xhline{1.2pt}
\rowcolor{tableheadcolor!20} \mbox{Method} & \mbox{Ctx-59\up} & \mbox{Ctx-459\up} & \mbox{Ctx ZIoU\down} & \mbox{ADE-150\up} & \mbox{ADE-847\up} & \mbox{ADE ZIoU\down} & \mbox{$\Delta_{\rm vocab}$} & \mbox{MCMR@0.5 (\%)} \\
\Xhline{1.2pt}
\rowcolor{white} \multicolumn{9}{l}{\textbf{Attention-edited CLIP OVSS}} \\
\rowcolor{gray!10} MaskCLIP & 8.15 & 1.22 & 64.1 & 1.88 & 0.53 & 62.9 & 4.14 & 84.4 \\
\rowcolor{white} MaskCLIP-Attn & 8.35 & 1.25 & 63.4 & 1.82 & 0.55 & 63.3 & 4.19 & 85.8 \\
\rowcolor{gray!10} MaskCLIP-Attn-Slide & 11.87 & 1.94 & 50.5 & 4.61 & 1.52 & 32.9 & 6.51 & 54.3 \\
\rowcolor{white} SCLIP & 34.14 & 6.68 & 38.1 & 16.46 & 5.88 & 35.2 & 19.02 & 33.0 \\
\rowcolor{gray!10} NACLIP & \underline{38.36} & \underline{7.79} & 37.0 & \underline{19.12} & 6.24 & 33.1 & 21.72 & 34.5 \\
\rowcolor{white} CLIPtrase & 34.58 & 7.54 & 54.2 & 17.04 & 5.82 & 59.8 & 19.13 & n.a. \\
\rowcolor{gray!10} SC-CLIP & \textbf{40.21} & \textbf{8.34} & 40.6 & \textbf{20.06} & \textbf{7.75} & 38.0 & 22.09 & 36.3 \\
\rowcolor{white} ResCLIP & 36.85 & 7.70 & 38.6 & 18.07 & \underline{6.73} & 36.2 & 20.24 & 33.5 \\
\Xhline{1.2pt}
\rowcolor{white} \multicolumn{9}{l}{\textbf{CLIP with vision foundation models}} \\
\rowcolor{gray!10} ProxyCLIP & 39.31 & 8.41 & 41.0 & 19.59 & 7.30 & 35.7 & 21.60 & 39.4 \\
\rowcolor{white} CorrCLIP & \textbf{48.68} & \textbf{11.88} & 43.0 & \textbf{26.96} & \textbf{9.51} & 44.5 & 27.12 & 42.0 \\
\rowcolor{gray!10} Trident & \underline{40.99} & \underline{8.97} & 43.3 & \underline{20.91} & \underline{7.80} & 42.5 & 22.56 & 43.0 \\
\rowcolor{white} CASS & 40.27 & 8.38 & 42.1 & 20.32 & 7.36 & 42.5 & 22.43 & 37.9 \\
\Xhline{1.2pt}
\rowcolor{white} \multicolumn{9}{l}{\textbf{Diffusion and reference based OVSS}} \\
\rowcolor{gray!10} FreeDA & 43.42 & 8.97 & 41.2 & 23.19 & 6.85 & 36.7 & 25.39 & 47.6 \\
\Xhline{1.2pt}
\rowcolor{white} \multicolumn{9}{l}{\textbf{Class agnostic proposals with VLM naming}} \\
\rowcolor{white} SAM-AMG + CLIP & 17.07 & 3.55 & n.a. & 11.67 & 4.85 & n.a. & 10.17 & 81.7 \\
\rowcolor{gray!10} SAM-AMG + SigLIP & \textbf{20.55} & \textbf{5.84} & n.a. & \textbf{16.76} & \underline{8.89} & n.a. & 11.29 & 67.5 \\
\rowcolor{white} DINOv2 + SAM + CLIP & 16.35 & 3.41 & n.a. & 11.36 & 4.84 & n.a. & 9.73 & 82.2 \\
\rowcolor{gray!10} DINOv2 + SAM + SigLIP & \underline{19.65} & \underline{5.48} & n.a. & \underline{16.46} & \textbf{8.90} & n.a. & 10.86 & 67.7 \\
\Xhline{1.2pt}
\rowcolor{white} \multicolumn{9}{l}{\textbf{Compact training based references}} \\
\rowcolor{white} SAN & 52.43 & 12.75 & 47.8 & 27.56 & 10.03 & 51.2 & 28.60 & 31.6 \\
\Xhline{1.2pt}
\end{tabular}
\par\vspace{2pt}
\end{table}
\endgroup

\subsection{E2 Large Vocabulary Robustness and Category Ambiguity}
\label{sec:e2-large-vocab}

\leader{Large Vocabulary Robustness and Naming Ambiguity.}
E2 compares Context-59 with Context-459 and ADE-150 with ADE-847 on paired images, using each target's native vocabulary and annotation taxonomy (Table~\ref{tab:e2-ambiguity}). The fixed-GT experiment uses the same 2,000 ADE-150 and 5,105 Context-59 images, base GT classes, valid pixels, and inference settings at every vocabulary size. Each method keeps its base class names and indices. For each target, we append the same distractors in the same order (seed~0), giving 150, 300, 500, and 847 candidates for ADE and 59, 150, 300, and 459 for Context. Predictions of appended candidates count as errors on valid base-GT pixels. Appendix Table~\ref{tab:fixed-gt-expansion} reports the curves for all 17 methods.

Table~\ref{tab:e2-ambiguity} reports mIoU, ZIoU and MCMR in percent, with MCMR as the equal-target mean over Context-459 and ADE-847. Diagnostic columns are unranked. The label n.a. denotes unavailable readouts, including proposal ZIoU and CLIPtrase\textquotesingle s common-GT MCMR.

Across all 34 fixed-GT evaluation curves, mIoU is lower at the largest vocabulary size than at the corresponding base vocabulary size. CorrCLIP drops from 26.96 to 19.41 on ADE-150 and from 48.68 to 45.32 on Context-59. On ADE-150, MaskCLIP drops from 1.88 to 1.47. This small drop reflects its low starting score and does not indicate robustness. For each of the 17 evaluated configurations, the fixed-GT mIoU drops are smaller than the corresponding native-vocabulary drops on both targets. Unlike the fixed-GT control, the native comparison also changes the taxonomy and the classes being scored.

\obs[obs:e2-silence]{Many Classes Receive Zero IoU Under Large Vocabularies}
CorrCLIP's native mIoU drops from 48.68 to 11.88 on Context and from 26.96 to 9.51 on ADE, a mean decrease of 27.12 mIoU. Its union-supported ZIoU rates are 43.05\% on Context-459 and 44.51\% on ADE-847, so close to half of the union-supported classes receive no correct overlap. On Context-459, NACLIP has a ZIoU rate of 37.0\% and an mIoU of 7.79, both lower than those of CorrCLIP. A lower ZIoU therefore does not imply a higher mIoU. mIoU depends on how many classes reach nonzero IoU and on how well those classes are segmented, while ZIoU only counts the classes with no correct overlap, so the two columns are read together.

\obs[obs:e2-separable]{Common-GT Analysis Separates Spatial Matching and Naming Errors}
On Context-459 at $\tau=0.5$, CorrCLIP has 41.68\% correct-name, 24.45\% wrong-name, and 33.87\% below-threshold units. The corresponding fractions for SAM-AMG+SigLIP are 13.19\%, 29.81\%, and 57.00\%. Conditional MCMR is 36.98\% for CorrCLIP and 69.33\% for SAM-AMG+SigLIP. On ADE-847, their below-threshold fractions are 48.96\% and 53.21\%, respectively. Across the four proposal methods and two targets, 53--59\% of GT units fall below threshold. Failed matching and wrong names after matching thus both account for a large share of GT units. All matches are taken from the final semantic maps, and every method is scored on the same GT units, with $N=33{,}026$ on Context-459 and $N=20{,}369$ on ADE-847. A change in coverage can therefore be traced to its source. A below-threshold unit that becomes a correct-name match raises both coverage and the correct-name fraction, while one that receives a wrong name raises coverage alone. This holds even when two methods match different subsets of GT units. Appendix Tables~\ref{tab:common-context}--\ref{tab:common-sensitivity} give the counts, fractions, and sensitivity analysis at $\tau=0.75$.

\begin{figure}[!ht]
    \centering
    \includegraphics[width=\linewidth,height=0.45\textheight,keepaspectratio]{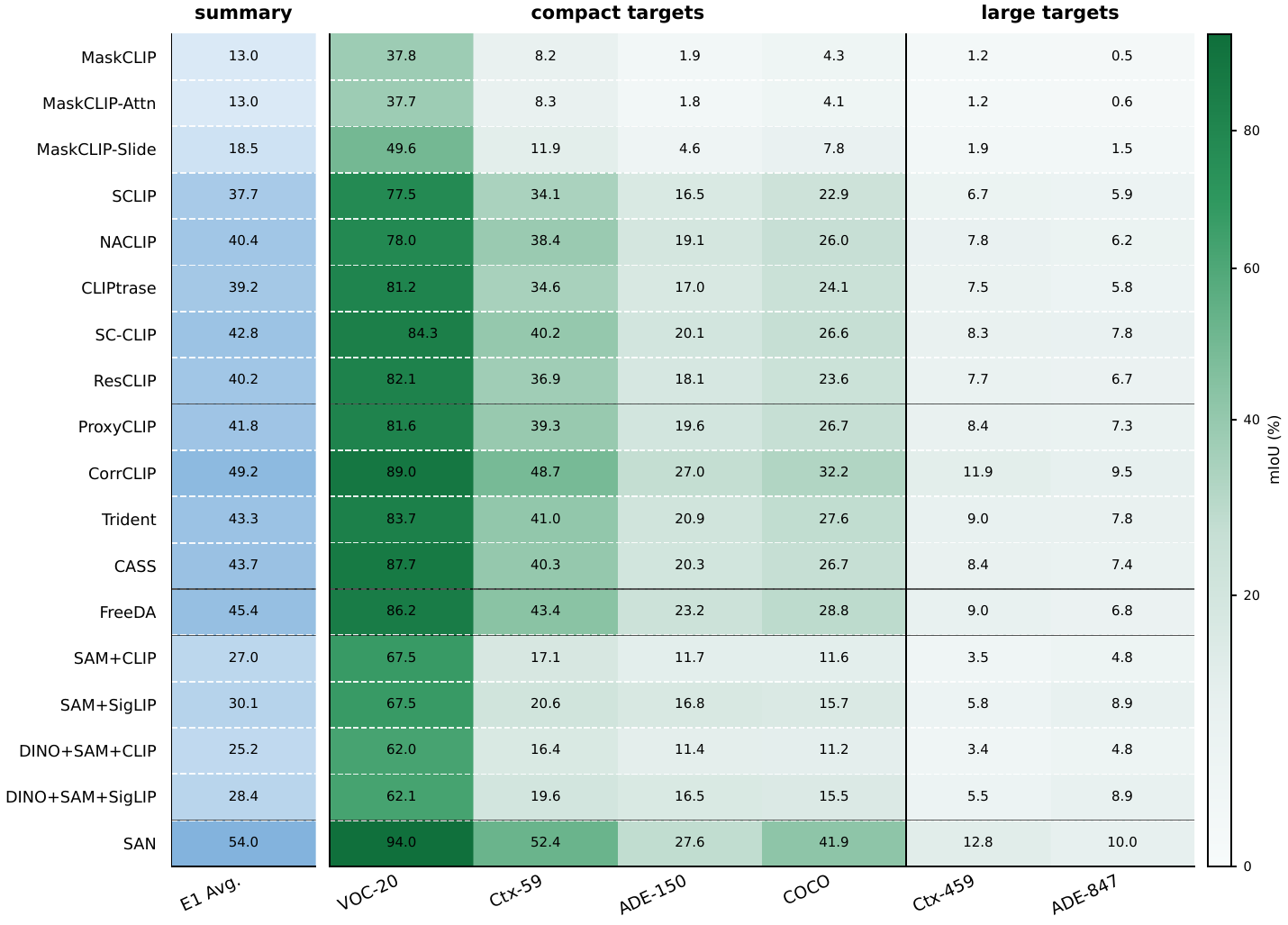}
    \caption{Per-method mIoU across targets. In the method labels, SAM+CLIP and SAM+SigLIP are the SAM-AMG pipelines, DINO is short for DINOv2, and MaskCLIP-Slide is MaskCLIP-Attn-Slide.}
    \label{fig:core-heatmap}
\end{figure}

\begin{figure}[!htbp]
    \centering
    \includegraphics[
        width=\linewidth,
        height=0.265\textheight,
        keepaspectratio
    ]{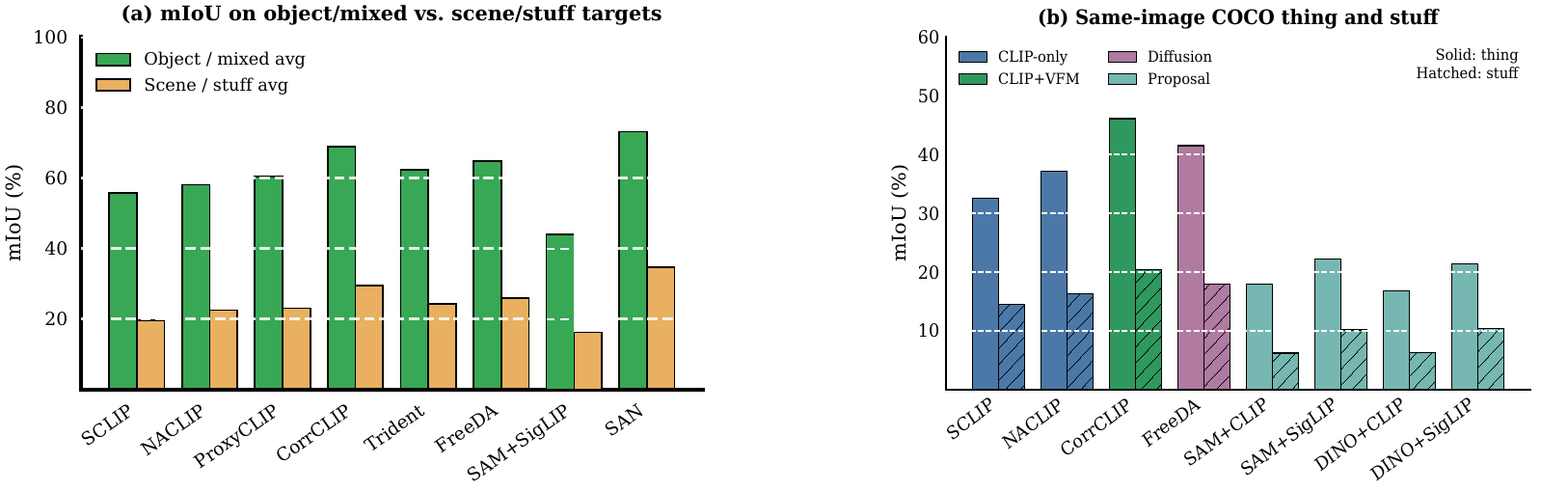}
    \vspace{-0.5em}
    \caption{Cross-dataset group averages (left) and thing--stuff mIoU on the same COCO evaluation images (right).}
    \label{fig:e3-stability}
\end{figure}

\subsection{E3 Cross-Dataset Performance}
\label{sec:e3-generalization}

\leader{Cross-Dataset Performance.}
E3 reports variation across four compact datasets under each method's disclosed native configurations. Table~\ref{tab:e1-effectiveness} gives per-target mIoU, Mean, Worst and each method\textquotesingle s worst dataset over this declared target set. Figure~\ref{fig:e3-stability}(a) averages VOC-20 with Context-59 for the object/mixed group and ADE-150 with COCO-Stuff-171 for the scene/stuff group. Figures~\ref{fig:e3-stability}(b) and~\ref{fig:e4-speed-perf} use short labels. CLIP-only and CLIP dense refer to the dense CLIP edits, while DINO+CLIP and DINO+SigLIP refer to the DINOv2-guided SAM pipelines.

\obs[obs:e3-worst]{Worst-Target mIoU Shows Weaknesses Hidden by the Mean}
The mean keeps the strongest dense training-free methods near the top, and the worst-target column shows how far each of them falls. CorrCLIP averages 49.22 mIoU and scores 26.96 on its worst target. FreeDA averages 45.40 with a minimum of 23.19. The mean and minimum are 43.75 and 20.32 for CASS, 43.31 and 20.91 for Trident, and 42.79 and 20.06 for SC-CLIP. ADE-150 yields the lowest mIoU for the dense and diffusion-prototype methods in Table~\ref{tab:e1-effectiveness}. The proposal configurations have their lowest mIoU on COCO-Stuff-171, with scores from 11.20 to 15.72. Among the training-free methods, the worst-target column changes the order only for CASS and Trident. CASS has the higher mean, 43.75 against 43.31, but Trident has the higher worst-target score, 20.91 against 20.32.
Across the same 4,894 COCO images containing both thing and stuff annotations, all eight evaluated methods achieve lower mIoU on stuff categories (Figure~\ref{fig:e3-stability}(b), Appendix Table~\ref{tab:thing-stuff}). CorrCLIP scores 46.09 on things and 20.41 on stuff. SAM-AMG+SigLIP scores 22.20 and 10.15, respectively. With either naming encoder, SAM-AMG achieves higher thing mIoU, whereas DINOv2-guided SAM achieves higher stuff mIoU. An overall COCO score would hide this reversal. The separate thing and stuff scores show which part of the label space each proposal configuration handles better.

\vspace{-0.4em}
\subsection{E4 Efficiency and Practical Cost}
\label{sec:e4-efficiency}

\leader{Practical Efficiency.}
We time inference on an A100 80GB PCIe with batch size 1 and four CPU threads, synchronizing CUDA around each image. The timer covers preprocessing, transfers, inference, and post-processing from decoded RGB in memory to a CPU semantic label map. Loading, decoding, class setup, saving, and scoring are outside the timed interval. For the four proposal configurations and online CorrCLIP with SAM2-8, Figure~\ref{fig:e4-speed-perf} plots full-validation mIoU against test cost, which is the latency measured on a shared set of 4,000 images (1,000 per compact target). Each timing session uses five warmup images. Appendix Table~\ref{tab:quality-latency} reports the matched measurements and their 95\% intervals. The remaining timings come from the 100-image overview in Appendix Table~\ref{tab:timing-overview}.

\begin{figure}[!htbp]
\centering
\includegraphics[width=\linewidth]{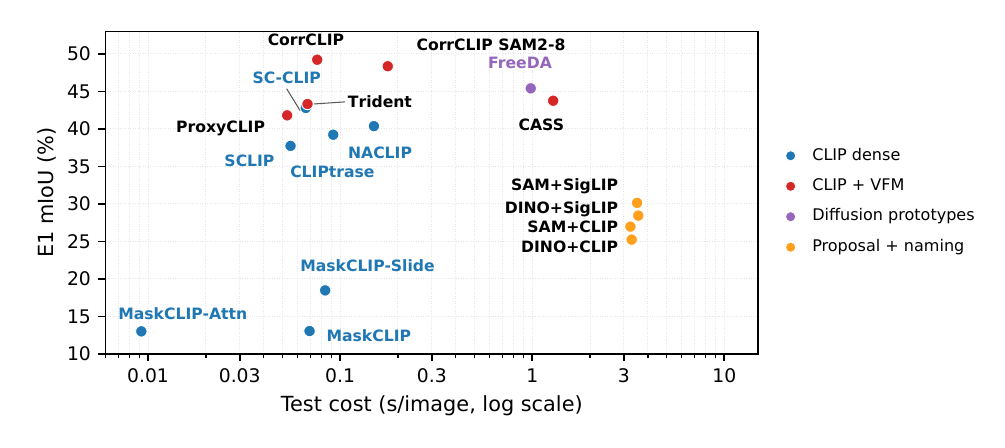}
\caption{Mean mIoU on four compact targets versus per-image inference time (log scale). Cached CorrCLIP and FreeDA exclude offline artifact construction costs. Appendix~\ref{app:efficiency-accounting} details the overview and matched timing configurations.}
\label{fig:e4-speed-perf}
\end{figure}

\obs[obs:e4-pareto]{Segmentation Quality and Computational Cost Depend on the Inference Configuration}
Among the five matched configurations, online CorrCLIP with SAM2-8 achieves both the highest mean mIoU (48.35\%) and the lowest latency (0.1770 s/image). The four proposal configurations score 25.23--30.13 at 3.2454--3.5662 s/image, roughly 18 to 20 times the latency of online CorrCLIP. In Figure~\ref{fig:e4-speed-perf}, they form a tight cluster on the logarithmic latency axis, and online CorrCLIP lies above and to the left of it. SigLIP raises mIoU and latency in both proposal pipelines. For SAM-AMG, Mean and Worst increase by 3.17 and 4.09 mIoU at an extra 0.2684 s/image. The cached CorrCLIP and FreeDA overview points exclude offline construction, so their latencies are not directly comparable with the five matched configurations.

\subsection{Cross-Event Observations}
\label{sec:cross-event-summary}

\leader{Summary Across Events.}
Across the four evaluation events, good compact-vocabulary results do not reliably carry over to deployment. The ranking suggested by E1 becomes incomplete once vocabulary coverage, worst-target behavior and inference cost are considered, and methods with similar compact mIoU can differ widely in E2--E4. Each event captures something the others miss, so no single score preserves all of their conclusions. The two observations below summarize this evidence.
\vspace{0.3em}
\begin{figure}[!htbp]\centering
\begin{minipage}{\linewidth}
    \centering
    \includegraphics[
        width=\linewidth,
        height=0.48\textheight,
        keepaspectratio,
    ]{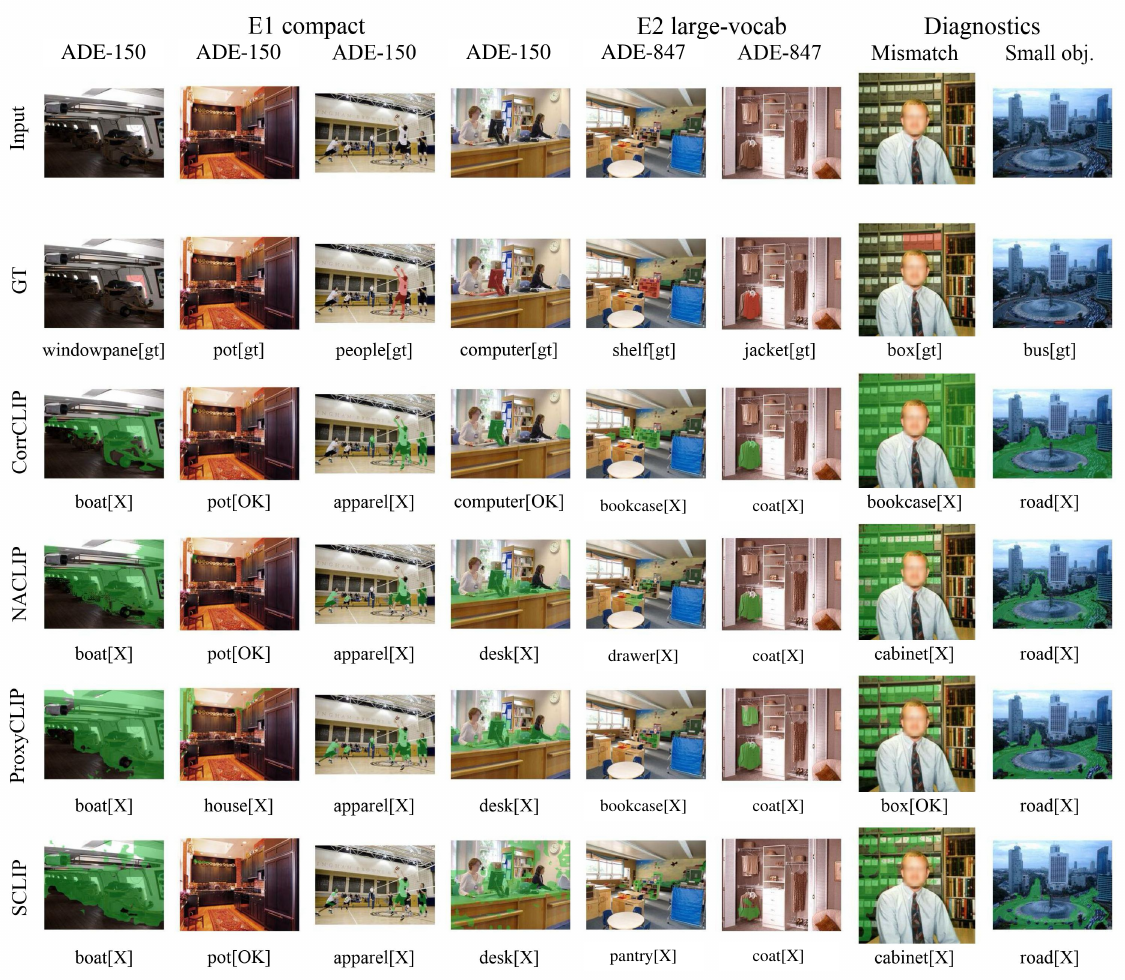}
    \vspace{-0.4em}
    \caption{Qualitative comparison on eight ADE20K validation images. From left to right, the columns show four ADE-150 examples, two ADE-847 examples, a naming mismatch on a box, and a small object. Input and ground truth occupy the first two rows, followed by CorrCLIP, NACLIP, ProxyCLIP, and SCLIP. Red marks the GT region. Green overlays show the pixels predicted as the class that is most frequent within the GT region. [gt] gives the GT class, and [OK] and [X] mark class agreement or disagreement without an IoU threshold.}
    \label{fig:qualitative-comparison}
\end{minipage}
\end{figure}

\obs[obs:cross-merge]{A Single mIoU Score Merges Distinct Failure Modes}
On ADE-847, SC-CLIP and Trident reach almost the same mIoU, 7.75 and 7.80 (Table~\ref{tab:e2-ambiguity}), but their errors differ. Trident has a higher union-supported ZIoU, 42.5\% against 38.0\%. In the common-GT audit, it leaves fewer units below the matching threshold, 66.02\% against 72.63\%, and gives the wrong name to more of them, 16.09\% of all units against 11.01\% (Appendix Table~\ref{tab:common-ade}). Context-459 shows the same pattern, where SC-CLIP and Trident obtain 8.34 and 8.97 mIoU. Trident matches more GT units, but a larger share of its classes never receives a correct pixel and more of its matches carry the wrong name. Their similar mIoU therefore hides different error profiles.

\obs[obs:cross-small]{Small Regions Remain Difficult for All Five Evaluated Methods}
Across the 2,000 ADE-150 images, all five methods score lower in smaller size bins (Appendix Table~\ref{tab:app-component-size}). For large, medium, and small regions, CorrCLIP's component cIoUs are 0.5241, 0.2489, and 0.0672. SCLIP scores 0.2696, 0.1027, and 0.0330 in the same bins. CorrCLIP leads in every bin, but for both methods the small-region score is only about one eighth of the large-region score. Semantic mIoU pools pixels per class, so a few large regions can dominate a class score while many small regions of the same class are missed. Component cIoU scores each GT component separately and keeps these misses visible. Small regions also differ from large ones in class and scene context, and the size bins do not separate these effects.

\subsection{Qualitative Analysis and Case Studies}
\label{sec:qualitative-overview}

Figure~\ref{fig:qualitative-comparison} shows image-level predictions from four training-free methods. In the first and third ADE-150 examples, all four methods predict \emph{boat} for the ground-truth \emph{windowpane} and \emph{apparel} for the \emph{people}. In the ADE-847 examples, the \emph{shelf} is labeled \emph{bookcase}, \emph{drawer} or \emph{pantry}, and all four methods label the \emph{jacket} as \emph{coat}. In the last two columns, three methods assign an incorrect category label to the \emph{box}, and all four methods predict \emph{road} for the small \emph{bus} region. Appendix~\ref{app:case-studies} provides additional examples and close-ups.
\endgroup

\section{Conclusion}

We introduce a fixed-protocol benchmark for training-free open-vocabulary segmentation. The protocol measures compact-vocabulary effectiveness, large-vocabulary robustness, cross-dataset performance under disclosed native configurations, and practical cost. Our results show that strong compact-vocabulary mIoU does not guarantee reliable performance after vocabulary expansion or target shift. Common-GT analysis finds large fractions of below-threshold spatial matches and incorrect category assignments among matched units. The diagnostics also expose zero-IoU classes and weak small-component segmentation, and the efficiency study shows large cost differences among methods with similar segmentation quality. These results argue for reporting robustness, diagnostic evidence, and practical cost alongside aggregate mIoU, since each carries information that a single score would lose. The released protocol and artifacts provide a common basis for comparing methods across targets and deployment budgets.

\section*{Acknowledgment}

Xiao Luo is partially supported by NSF 2616633. Hang Zhou is partially supported by the SDSS Computational Data Science \& AI Cloud Pilot Program at the University of North Carolina at Chapel Hill.

\appendix
\begingroup
\captionsetup[table]{position=top,font=normalsize,labelfont=normalfont,textfont=normalfont,skip=6pt}
\setlength{\parskip}{4pt}
\setlength{\textfloatsep}{8pt plus 2pt minus 2pt}
\setlength{\intextsep}{8pt plus 2pt minus 2pt}
\setlength{\floatsep}{8pt plus 2pt minus 2pt}
\section{Appendix Overview}
\label{app:overview}

Sections~\ref{app:protocol-details} and~\ref{app:metric-definitions} give the evaluation setup and metric definitions. Section~\ref{app:additional-diagnostics} gives full diagnostic results and a worked reporting example. Sections~\ref{app:case-studies} and~\ref{app:efficiency-accounting} cover case studies and efficiency accounting.

\section{Protocol and Reproducibility Details}
\label{app:protocol-details}

\subsection{Training-Free Eligibility}
\label{app:training-free-checklist}

All backbones, proposal models, prompt banks and output adapters are public or reproducible and fixed before evaluation. Each reported result uses a fixed inference code path and vocabulary. Target data, including validation feedback, cannot be used for training or for any tuning. Closed APIs, unreproducible generative MLLM selection, and post-hoc decisions such as repairing class names or dropping failed classes or methods fall outside the strict benchmark.

\subsection{Terminology}
\label{app:terminology}

OVS and OVSS denote open-vocabulary segmentation and open-vocabulary semantic segmentation. VLM, VFM, and MLLM denote vision--language, vision foundation, and multimodal large language models. GT denotes ground truth. SAM-AMG is SAM's automatic mask generator. The four method families are dense CLIP edits (CM), VFM-assisted maps (VM), diffusion prototypes (DM), and proposal naming (PN).

\subsection{Inference Configurations}
\label{app:inference-configurations}

Compact results use the declared native configurations. Table~\ref{tab:native-settings} lists the released settings that change across targets. Each RCS or SFR pair gives the module's attention scale followed by its mixing weight with the original attention.

\begin{table}[!htbp]
\centering
\footnotesize
\setlength{\tabcolsep}{8pt}
\renewcommand{\arraystretch}{1.03}
\caption{Dataset-specific released inference settings.}\label{tab:native-settings}
\begin{tabular}{llcccc}
\toprule
Method & Setting & VOC & Context & ADE & COCO \\
\midrule
SCLIP & Resize short side & 336 & 336 & 336 & 448 \\
\addlinespace[1.5pt]
NACLIP & slide\_crop & 0 & 224 & 224 & 224 \\
\addlinespace[1.5pt]
ResCLIP & slide\_crop & 0 & 224 & 224 & 224 \\
ResCLIP & temp\_thd & 0.10 & 0.25 & 0.25 & 0.11 \\
ResCLIP & RCS weights & 2 / 0.6 & 2 / 0.4 & 2 / 0.3 & 2 / 0.4 \\
ResCLIP & SFR weights & 2.1 / 0.6 & 1.8 / 0.7 & 2.1 / 0.7 & 1.8 / 0.7 \\
\addlinespace[1.5pt]
Trident & Resize short side & 336 & 576 & 576 & 448 \\
Trident & slide\_stride & 112 & 224 & 224 & 224 \\
Trident & cos\_fac & 0 & 1.2 & 1.2 & 1.2 \\
Trident & refine\_neg\_cos & True & True & False & True \\
Trident & coarse\_thresh & 0.20 & 0.15 & 0.05 & 0.05 \\
\addlinespace[1.5pt]
CASS & global\_semantics\_weight & 0.40 & 0.25 & 0.30 & 0.20 \\
CASS & mean\_vector\_weight & 0.02 & 0.04 & 0.05 & 0.02 \\
CASS & h\_threshold & 0.10 & 0.09 & 0.06 & 0.02 \\
\addlinespace[1.5pt]
FreeDA & Superpixel sigma & 0.7 & 1.0 & 1.0 & 1.0 \\
FreeDA & Superpixel min\_size & 20 & 20 & 20 & 100 \\
\bottomrule
\end{tabular}
\end{table}

For large vocabularies, SCLIP, NACLIP, and ResCLIP use a short side of 448 pixels. CASS retains the corresponding compact settings. ResCLIP retains its compact attention weights and thresholds. These large-vocabulary settings are adapted from the released presets for our benchmark. Table~\ref{tab:implementation-settings} records the backbones and inference geometry, including cached and online CorrCLIP. Both CorrCLIP configurations use MetaCLIP and DINO~\citep{xu2024demystifying,caron2021emerging}. For VOC-20, the ResCLIP timing overview uses \texttt{slide\_crop=224}.

\begin{table}[!htbp]
\centering
\footnotesize
\setlength{\tabcolsep}{5pt}
\renewcommand{\arraystretch}{1.03}
\caption{Backbones and inference settings.}\label{tab:implementation-settings}
\begin{tabular}{
>{\raggedright\arraybackslash}p{\dimexpr .255\linewidth-2\tabcolsep\relax}
>{\raggedright\arraybackslash}p{\dimexpr .325\linewidth-2\tabcolsep\relax}
>{\raggedright\arraybackslash}p{\dimexpr .380\linewidth-2\tabcolsep\relax}}
\toprule
Method & Backbone or adapter & Inference setup \\
\midrule
MaskCLIP & Repository adapter & Full-image output \\
MaskCLIP-Attn & CLIP attention adapter & Full-image output \\
MaskCLIP-Attn-Slide & CLIP sliding-window adapter & Sliding-window output \\
\addlinespace[2pt]
SCLIP & CLIP ViT-B/16 & Short side 336 (448 on COCO-Stuff-171) \\
NACLIP & CLIP ViT-B/16 & Short side 336, sliding off on VOC only \\
CLIPtrase & Released self-CLIP & Center crop 336 \\
SC-CLIP & CLIP ViT-B/16 & Short side 336, native settings \\
ResCLIP & CLIP ViT-B/16 & Short side 336, native per-target settings \\
ProxyCLIP & CLIP ViT-B/16 w/~DINO & Short side 336, native settings \\
CorrCLIP & MetaCLIP ViT-B/16 w/~DINO ViT-B/8 & Short side 336, cached region masks \\
Trident & CLIP ViT-B/16 w/~DINO ViT-B/16 and SAM ViT-B (final refinement off) & Short sides 336/576/576/448 in target order, crop 336, native strides and settings \\
CASS & CLIP ViT-B/16 w/~DINO ViT-B/8 & Short side 336, native per-target settings \\
FreeDA & CLIP ViT-L/14 w/~DINOv2 ViT-L/14 & Short side and crop 448, stride 224 \\
\addlinespace[2pt]
SAM-AMG w/~CLIP & SAM ViT-H w/~CLIP ViT-L/14 & Original-frame SAM masks \\
SAM-AMG w/~SigLIP & SAM ViT-H w/~SigLIP SO400M/14 & Original-frame SAM masks \\
DINOv2-guided SAM w/~CLIP & DINOv2-base, SAM ViT-H w/~CLIP ViT-L/14 & Original-frame masks, DINOv2 guidance \\
DINOv2-guided SAM w/~SigLIP & DINOv2-base, SAM ViT-H w/~SigLIP SO400M/14 & Original-frame masks, DINOv2 guidance \\
\addlinespace[2pt]
CorrCLIP online SAM2-8 & MetaCLIP w/~DINO and SAM2 Hiera-L & Short side 336, online SAM2 (8 points/side) \\
\bottomrule
\end{tabular}
\par\smallskip
\parbox{0.94\linewidth}{\raggedright FP32 is used for MaskCLIP, CLIPtrase, FreeDA, and the four proposal-naming variants. The other configurations report FP16/FP32.}
\end{table}

\subsection{Unified Output Adapters}
\label{app:unified-adapters}

Each adapter is fixed before evaluation. For dense-score methods such as MaskCLIP, SCLIP and CorrCLIP, we resize the class-score tensor $S\in\mathbb{R}^{H\times W\times |\mathcal{C}|}$ to the evaluation grid, mask ignored pixels, and predict $\hat{y}(p)=\arg\max_c S_{p,c}$. For methods that release a refined map, such as Trident, CASS and ResCLIP, we resize that map and apply the same ignore mask. Each connected-component record includes its mask, class, area, aggregate score where available, and best GT overlap.

In proposal naming, a frozen CLIP or SigLIP model scores each SAM-AMG or DINOv2-guided SAM proposal against the fixed vocabulary. Fixed non-maximum suppression and score order resolve overlaps before rasterization. The diagnostic record contains the mask, label, score vector when available, rank, best GT match, and label agreement. Trained references use their released semantic predictions without target fine-tuning and are reported separately.

\FloatBarrier

\subsection{Vocabulary and Label-Space Handling}
\label{app:vocabulary-handling}

All rankings use mIoU over the official class IDs of each dataset. Class names are normalized only for prompts and logs. A prediction assigned to a different official class ID is therefore counted as a wrong-name match, even when the predicted class name is synonymous with the ground-truth class name. The compact and large versions of Context and ADE use the same images, so $\Delta_{\mathrm{vocab}}$ summarizes the combined change in candidate names and taxonomy.

\section{Metric and Diagnostic Definitions}
\label{app:metric-definitions}

\subsection{Standard Semantic Metrics}
\label{app:standard-metrics}

For a dataset with valid class set $\mathcal{C}_{\mathrm{valid}}$, the per-class IoU is
\begin{equation}
\mathrm{IoU}_c=
\frac{\mathrm{TP}_c}
{\mathrm{TP}_c+\mathrm{FP}_c+\mathrm{FN}_c},
\label{eq:iou}
\end{equation}
where ignored pixels are removed from all counts and $\mathcal{C}_{\mathrm{valid}}$ contains the classes with either predicted or ground-truth support under the dataset protocol, following the MMSegmentation convention~\citep{mmseg2020}. The mean IoU over a single target is
\begin{equation}
\mathrm{mIoU}=
\frac{1}{|\mathcal{C}_{\mathrm{valid}}|}
\sum_{c\in\mathcal{C}_{\mathrm{valid}}}\mathrm{IoU}_c ,
\label{eq:miou}
\end{equation}
which is the primary quality metric for E1--E3. Given a target set $\mathcal{T}$, we report the mean mIoU across targets together with the worst-case target,
\begin{equation}
\overline{\mathrm{mIoU}}=
\frac{1}{|\mathcal{T}|}
\sum_{t\in\mathcal{T}}\mathrm{mIoU}^{(t)},
\quad
\mathrm{mIoU}_{\min}=
\min_{t\in\mathcal{T}}\mathrm{mIoU}^{(t)} ,
\label{eq:miou-avg-worst}
\end{equation}
where the worst-target score shows weak targets that a high mean can hide.

\subsection{Large-Vocabulary and Ambiguity Metrics}
\label{app:large-vocab-metrics}

E2 adds metrics that explain why large label spaces remain difficult even when compact mIoU is strong. To summarize how performance changes under paired candidate-set and taxonomy expansion, we report the compact-to-large degradation
\begin{equation}
\Delta_{\mathrm{vocab}}=
\tfrac{1}{2}
\Big[
\bigl(\mathrm{mIoU}_{\mathrm{Ctx59}}-\mathrm{mIoU}_{\mathrm{Ctx459}}\bigr)
+
\bigl(\mathrm{mIoU}_{\mathrm{ADE150}}-\mathrm{mIoU}_{\mathrm{ADE847}}\bigr)
\Big],
\label{eq:delta-vocab}
\end{equation}
where the two paired terms are the Context and ADE compact-to-large drops. The zero-IoU class rate is computed over the per-class IoUs of Eq.~\eqref{eq:iou},
\begin{equation}
    \mathrm{ZIoU}=
    \frac{1}{|\mathcal{C}_{\mathrm{valid}}|}
    \sum_{c\in\mathcal{C}_{\mathrm{valid}}}
    \mathbf{1}[\mathrm{IoU}_c=0].
\label{eq:ziou}
\end{equation}
A high $\mathrm{ZIoU}$ indicates that many union-supported classes achieve no correct pixel-level overlap, even when the average mIoU is nonzero. Table~\ref{tab:e2-ambiguity} uses union-supported classes for ZIoU.

For each image--GT-class unit $G_i$, let $P_c$ be the valid pixels assigned to candidate class $c$ in the final semantic map. Select $c_i^*=\arg\max_c\mathrm{IoU}(G_i,P_c)$, breaking ties by the lowest candidate index. Matching is independent for each unit. At threshold $\tau$, the partition is
\begin{align}
C_\tau&=\sum_i\mathbf{1}[\mathrm{IoU}(G_i,P_{c_i^*})\geq\tau]\mathbf{1}[c_i^*=y_i],\\
W_\tau&=\sum_i\mathbf{1}[\mathrm{IoU}(G_i,P_{c_i^*})\geq\tau]\mathbf{1}[c_i^*\ne y_i],\\
U_\tau&=\sum_i\mathbf{1}[\mathrm{IoU}(G_i,P_{c_i^*})<\tau],\qquad N=C_\tau+W_\tau+U_\tau,\\
\mathrm{Coverage}_\tau&=(C_\tau+W_\tau)/N,\qquad \mathrm{MCMR}@\tau=W_\tau/(C_\tau+W_\tau).
\label{eq:mcmr}
\end{align}
The fractions $C_\tau/N$, $W_\tau/N$ and $U_\tau/N$ share $N$ across methods. Conditional MCMR uses each method's own matched subset and is undefined when $C_\tau+W_\tau=0$. Results use $\tau=0.5$ and sensitivity threshold 0.75. All valid GT pixels are scored, and appended distractor predictions count as errors against base classes in the fixed-GT control. The protocol-specific rule for $C$, $W$ and $U$ is related to mask-wise evaluation~\citep{huang2025revisit}. It uses final semantic-map category pixel sets and image--GT-class units. PQ~\citep{kirillov2019panoptic} uses its segment correspondence and unmatched-segment penalties, while Open mIoU, Open AP and Open PQ~\citep{zhou2025rethinking} incorporate category similarity.

\subsection{Component-Size Diagnostic}
\label{app:component-size-diagnostic}

Ground-truth and predicted regions are 4-connected components of the same semantic class. For each GT component $g$ in bin $b$, select the predicted component with the highest IoU from $\mathcal{P}_{y(g)}$ of the same class, independently of other GT components. Missing matches receive zero. On ADE-150, the minimum GT component area is 128 pixels. The small, medium and large bins are $[128,1024)$, $[1024,9216)$ and $[9216,\infty)$ pixels.
\begin{equation}
\mathrm{cIoU}_b=\frac{1}{|\mathcal{G}_b|}\sum_{g\in\mathcal{G}_b}\max_{p\in\mathcal{P}_{y(g)}}\mathrm{IoU}(g,p).
\label{eq:ciou-bin}
\end{equation}
All five methods use the same 12,367 small, 12,588 medium and 8,993 large GT components on 2,000 images.

All five methods achieve lower component cIoU in smaller size bins (Table~\ref{tab:app-component-size}).
\FloatBarrier
\begin{table}[H]
\centering
\footnotesize
\setlength{\tabcolsep}{8pt}
\renewcommand{\arraystretch}{1.03}
\caption{Component cIoU by region size on ADE-150, reported on a 0--1 scale.}\label{tab:app-component-size}
\begin{tabular}{lrrr}
\toprule
Method & Large & Medium & Small \\
\midrule
CorrCLIP & 0.5241 & 0.2489 & 0.0672 \\
NACLIP & 0.3821 & 0.1673 & 0.0486 \\
ProxyCLIP & 0.3683 & 0.1614 & 0.0556 \\
ResCLIP & 0.3352 & 0.1417 & 0.0443 \\
SCLIP & 0.2696 & 0.1027 & 0.0330 \\
\bottomrule
\end{tabular}
\end{table}

\FloatBarrier

\section{Additional Diagnostic Readouts}
\label{app:additional-diagnostics}

\subsection{Mismatch Summary for E2}
\label{app:e2-mismatch-summary}

The $C/W/U$ audit uses 33,026 image--GT-class units on 5,105 Context-459 images and 20,369 units on 2,000 ADE-847 images. CLIPtrase is excluded from the full-image audit because its native evaluation uses a center crop. At $\tau=0.5$, CorrCLIP achieves 66.13\% coverage on Context-459, with a conditional MCMR of 36.98\% (Table~\ref{tab:common-context}).

\begin{table}[H]
\centering
\footnotesize
\setlength{\tabcolsep}{6pt}
\renewcommand{\arraystretch}{1.03}
\captionsetup{width=0.80\linewidth,justification=raggedright}
\caption{Context-459 common-GT audit at $\tau=0.5$ ($N=33{,}026$). Fractions, coverage and conditional MCMR are percentages.}\label{tab:common-context}
\begin{tabular}{lrrrrrrrr}
\toprule
 & \multicolumn{3}{c}{Counts} & \multicolumn{5}{c}{Rates (\%)} \\
\cmidrule(lr){2-4}\cmidrule(l){5-9}
Method & $C$ & $W$ & $U$ & $C/N$ & $W/N$ & $U/N$ & Cov. & MCMR \\
\midrule
MaskCLIP & 334 & 827 & 31,865 & 1.01 & 2.50 & 96.48 & 3.52 & 71.23 \\
MaskCLIP-Attn & 373 & 996 & 31,657 & 1.13 & 3.02 & 95.85 & 4.15 & 72.75 \\
MaskCLIP-Attn-Slide & 534 & 360 & 32,132 & 1.62 & 1.09 & 97.29 & 2.71 & 40.27 \\
SCLIP & 7,466 & 2,966 & 22,594 & 22.61 & 8.98 & 68.41 & 31.59 & 28.43 \\
NACLIP & 9,445 & 4,531 & 19,050 & 28.60 & 13.72 & 57.68 & 42.32 & 32.42 \\
SC-CLIP & 9,439 & 4,504 & 19,083 & 28.58 & 13.64 & 57.78 & 42.22 & 32.30 \\
ResCLIP & 8,666 & 3,762 & 20,598 & 26.24 & 11.39 & 62.37 & 37.63 & 30.27 \\
ProxyCLIP & 9,791 & 5,325 & 17,910 & 29.65 & 16.12 & 54.23 & 45.77 & 35.23 \\
CorrCLIP & 13,765 & 8,076 & 11,185 & 41.68 & 24.45 & 33.87 & 66.13 & 36.98 \\
Trident & 9,870 & 6,231 & 16,925 & 29.89 & 18.87 & 51.25 & 48.75 & 38.70 \\
CASS & 9,308 & 4,627 & 19,091 & 28.18 & 14.01 & 57.81 & 42.19 & 33.20 \\
FreeDA & 8,767 & 6,447 & 17,812 & 26.55 & 19.52 & 53.93 & 46.07 & 42.38 \\
SAM-AMG + CLIP & 2,848 & 12,244 & 17,934 & 8.62 & 37.07 & 54.30 & 45.70 & 81.13 \\
SAM-AMG + SigLIP & 4,355 & 9,846 & 18,825 & 13.19 & 29.81 & 57.00 & 43.00 & 69.33 \\
DINOv2 + SAM + CLIP & 2,625 & 12,036 & 18,365 & 7.95 & 36.44 & 55.61 & 44.39 & 82.10 \\
DINOv2 + SAM + SigLIP & 4,078 & 9,621 & 19,327 & 12.35 & 29.13 & 58.52 & 41.48 & 70.23 \\
SAN & 15,048 & 5,765 & 12,213 & 45.56 & 17.46 & 36.98 & 63.02 & 27.70 \\
\bottomrule
\end{tabular}
\end{table}

On ADE-847, CorrCLIP covers 51.04\% of units and misnames 47.02\% of the matched units (Table~\ref{tab:common-ade}).

\begin{table}[H]
\centering
\footnotesize
\setlength{\tabcolsep}{6pt}
\renewcommand{\arraystretch}{1.03}
\captionsetup{width=0.80\linewidth,justification=raggedright}
\caption{ADE-847 common-GT audit at $\tau=0.5$ ($N=20{,}369$). Fractions, coverage and conditional MCMR are percentages.}\label{tab:common-ade}
\begin{tabular}{lrrrrrrrr}
\toprule
 & \multicolumn{3}{c}{Counts} & \multicolumn{5}{c}{Rates (\%)} \\
\cmidrule(lr){2-4}\cmidrule(l){5-9}
Method & $C$ & $W$ & $U$ & $C/N$ & $W/N$ & $U/N$ & Cov. & MCMR \\
\midrule
MaskCLIP & 6 & 241 & 20,122 & 0.03 & 1.18 & 98.79 & 1.21 & 97.57 \\
MaskCLIP-Attn & 4 & 370 & 19,995 & 0.02 & 1.82 & 98.16 & 1.84 & 98.93 \\
MaskCLIP-Attn-Slide & 71 & 153 & 20,145 & 0.35 & 0.75 & 98.90 & 1.10 & 68.30 \\
SCLIP & 2,283 & 1,376 & 16,710 & 11.21 & 6.76 & 82.04 & 17.96 & 37.61 \\
NACLIP & 3,193 & 1,846 & 15,330 & 15.68 & 9.06 & 75.26 & 24.74 & 36.63 \\
SC-CLIP & 3,332 & 2,243 & 14,794 & 16.36 & 11.01 & 72.63 & 27.37 & 40.23 \\
ResCLIP & 3,061 & 1,772 & 15,536 & 15.03 & 8.70 & 76.27 & 23.73 & 36.66 \\
ProxyCLIP & 3,782 & 2,931 & 13,656 & 18.57 & 14.39 & 67.04 & 32.96 & 43.66 \\
CorrCLIP & 5,508 & 4,888 & 9,973 & 27.04 & 24.00 & 48.96 & 51.04 & 47.02 \\
Trident & 3,644 & 3,277 & 13,448 & 17.89 & 16.09 & 66.02 & 33.98 & 47.35 \\
CASS & 3,061 & 2,270 & 15,038 & 15.03 & 11.14 & 73.83 & 26.17 & 42.58 \\
FreeDA & 3,164 & 3,545 & 13,660 & 15.53 & 17.40 & 67.06 & 32.94 & 52.84 \\
SAM-AMG + CLIP & 1,627 & 7,588 & 11,154 & 7.99 & 37.25 & 54.76 & 45.24 & 82.34 \\
SAM-AMG + SigLIP & 3,276 & 6,255 & 10,838 & 16.08 & 30.71 & 53.21 & 46.79 & 65.63 \\
DINOv2 + SAM + CLIP & 1,611 & 7,502 & 11,256 & 7.91 & 36.83 & 55.26 & 44.74 & 82.32 \\
DINOv2 + SAM + SigLIP & 3,298 & 6,182 & 10,889 & 16.19 & 30.35 & 53.46 & 46.54 & 65.21 \\
SAN & 6,009 & 3,314 & 11,046 & 29.50 & 16.27 & 54.23 & 45.77 & 35.55 \\
\bottomrule
\end{tabular}
\end{table}

The sensitivity check raises the threshold to $\tau=0.75$ and recomputes MCMR within each method's smaller matched subset. For CorrCLIP, coverage falls to 45.90\% on Context-459 and 31.42\% on ADE-847, with conditional MCMR of 31.42\% and 41.29\%, respectively (Table~\ref{tab:common-sensitivity}).

\begin{table}[H]
\centering
\footnotesize
\setlength{\tabcolsep}{7pt}
\renewcommand{\arraystretch}{1.03}
\captionsetup{width=0.80\linewidth,justification=raggedright}
\caption{Common-GT audit sensitivity at $\tau=0.75$. All values are percentages.}\label{tab:common-sensitivity}
\begin{tabular}{lrrrr}
\toprule
 & \multicolumn{2}{c}{Context-459} & \multicolumn{2}{c}{ADE-847} \\
\cmidrule(lr){2-3}\cmidrule(l){4-5}
Method & Coverage & MCMR & Coverage & MCMR \\
\midrule
MaskCLIP & 0.35 & 53.45 & 0.04 & 87.50 \\
MaskCLIP-Attn & 0.42 & 41.30 & 0.06 & 100.00 \\
MaskCLIP-Attn-Slide & 0.31 & 24.27 & 0.02 & 75.00 \\
SCLIP & 11.02 & 14.12 & 4.24 & 24.77 \\
NACLIP & 18.85 & 18.46 & 7.34 & 22.99 \\
SC-CLIP & 17.65 & 20.24 & 9.21 & 26.76 \\
ResCLIP & 13.87 & 15.55 & 6.80 & 20.87 \\
ProxyCLIP & 21.76 & 23.18 & 12.56 & 29.79 \\
CorrCLIP & 45.90 & 31.42 & 31.42 & 41.29 \\
Trident & 25.36 & 27.46 & 14.53 & 35.62 \\
CASS & 18.87 & 19.87 & 9.38 & 27.43 \\
FreeDA & 18.46 & 30.28 & 11.10 & 40.03 \\
SAM-AMG + CLIP & 23.95 & 81.45 & 24.67 & 80.24 \\
SAM-AMG + SigLIP & 21.34 & 67.19 & 25.50 & 61.94 \\
DINOv2 + SAM + CLIP & 22.43 & 82.80 & 23.54 & 80.02 \\
DINOv2 + SAM + SigLIP & 19.92 & 67.64 & 24.73 & 61.57 \\
SAN & 42.71 & 22.18 & 26.35 & 28.13 \\
\bottomrule
\end{tabular}
\end{table}

\subsection{Fixed-GT Candidate Expansion}
\label{app:fixed-gt}
\label{tab:fixed-gt-curves}

For each target, we append the same sequence of distractor names to each method's compact vocabulary (seed~0). A distractor prediction on a valid pixel counts as a false negative for its ground-truth class. CLIPtrase uses its 336-pixel center crop throughout.

\begin{table}[H]
\centering
\footnotesize
\setlength{\tabcolsep}{4pt}
\renewcommand{\arraystretch}{1.03}
\caption{Fixed-ground-truth mIoU (\%) by candidate vocabulary size. Drop is the decrease from the smallest to the largest vocabulary, in percentage points.}\label{tab:fixed-gt-expansion}
\begin{tabular}{lrrrrrrrrrr}
\toprule
 & \multicolumn{5}{c}{ADE-150 ground truth} & \multicolumn{5}{c}{Context-59 ground truth} \\
\cmidrule(lr){2-6}\cmidrule(l){7-11}
Method & 150 & 300 & 500 & 847 & Drop & 59 & 150 & 300 & 459 & Drop \\
\midrule
MaskCLIP & 1.88 & 1.83 & 1.65 & 1.47 & 0.40 & 8.15 & 7.86 & 7.21 & 6.83 & 1.32 \\
MaskCLIP-Attn & 1.82 & 1.70 & 1.58 & 1.32 & 0.50 & 8.35 & 8.16 & 7.53 & 7.16 & 1.19 \\
MaskCLIP-Attn-Slide & 4.61 & 4.41 & 3.82 & 3.04 & 1.58 & 11.87 & 11.62 & 10.68 & 10.25 & 1.62 \\
SCLIP & 16.46 & 15.74 & 12.93 & 9.11 & 7.35 & 34.14 & 33.95 & 31.62 & 30.50 & 3.64 \\
NACLIP & 19.12 & 18.30 & 16.67 & 14.07 & 5.05 & 38.36 & 37.78 & 35.36 & 34.23 & 4.13 \\
CLIPtrase & 17.04 & 15.89 & 13.17 & 9.46 & 7.58 & 34.58 & 34.71 & 32.67 & 32.10 & 2.48 \\
SC-CLIP & 20.06 & 19.18 & 16.79 & 13.39 & 6.66 & 40.21 & 39.40 & 36.92 & 35.66 & 4.55 \\
ResCLIP & 18.07 & 17.25 & 15.29 & 12.33 & 5.74 & 36.85 & 36.44 & 34.03 & 33.02 & 3.83 \\
ProxyCLIP & 19.59 & 18.51 & 16.67 & 13.78 & 5.81 & 39.31 & 38.84 & 36.56 & 35.71 & 3.61 \\
CorrCLIP & 26.96 & 25.89 & 23.92 & 19.41 & 7.56 & 48.68 & 48.40 & 46.38 & 45.32 & 3.36 \\
Trident & 20.91 & 19.96 & 17.96 & 15.26 & 5.65 & 40.99 & 40.47 & 38.06 & 37.11 & 3.88 \\
CASS & 20.32 & 19.24 & 17.48 & 14.42 & 5.89 & 40.27 & 39.50 & 37.39 & 36.33 & 3.94 \\
FreeDA & 23.19 & 21.59 & 18.42 & 13.76 & 9.43 & 43.42 & 41.21 & 38.06 & 36.21 & 7.21 \\
SAM-AMG + CLIP & 11.67 & 10.13 & 9.24 & 7.23 & 4.44 & 17.07 & 17.26 & 15.78 & 14.80 & 2.26 \\
SAM-AMG + SigLIP & 16.76 & 16.56 & 15.97 & 14.48 & 2.28 & 20.55 & 20.90 & 20.09 & 19.28 & 1.27 \\
DINOv2 + SAM + CLIP & 11.36 & 9.92 & 9.17 & 7.18 & 4.18 & 16.35 & 16.53 & 14.89 & 13.88 & 2.47 \\
DINOv2 + SAM + SigLIP & 16.46 & 16.33 & 15.79 & 14.18 & 2.28 & 19.65 & 19.98 & 19.16 & 18.26 & 1.39 \\
\bottomrule
\end{tabular}
\end{table}

From the Context endpoints in Table~\ref{tab:e2-ambiguity}, the relative mIoU drop $(q_{59}-q_{459})/q_{59}$ ranges from 71.6\% for SAM-AMG with SigLIP to 85.0\% for MaskCLIP and MaskCLIP-Attn. The same table reports the mean absolute drop across the native Context and ADE pairs as $\Delta_{\mathrm{vocab}}$.

\subsection{Thing and Stuff Performance}
\label{app:thing-stuff}

Table~\ref{tab:thing-stuff} compares thing and stuff mIoU on the same 4,894 COCO images with shared GT and 171 candidate names. All eight evaluated methods achieve lower mIoU on stuff categories, with thing--stuff gaps between 10.53 and 25.68 mIoU.

\begin{table}[H]
\centering
\footnotesize
\setlength{\tabcolsep}{8pt}
\renewcommand{\arraystretch}{1.03}
\caption{Thing/stuff mIoU on 4,894 COCO images with 171 candidate names.}\label{tab:thing-stuff}
\begin{tabular}{lrrr}
\toprule
Method & Thing & Stuff & Difference (pp) \\
\midrule
CorrCLIP & 46.09 & 20.41 & 25.68 \\
NACLIP & 37.15 & 16.35 & 20.80 \\
SCLIP & 32.59 & 14.46 & 18.13 \\
FreeDA & 41.50 & 17.98 & 23.51 \\
SAM-AMG + CLIP & 17.91 & 6.19 & 11.73 \\
SAM-AMG + SigLIP & 22.20 & 10.15 & 12.05 \\
DINOv2 + SAM + CLIP & 16.83 & 6.30 & 10.53 \\
DINOv2 + SAM + SigLIP & 21.39 & 10.36 & 11.03 \\
\bottomrule
\end{tabular}
\end{table}

\subsection{Applying the Reporting Protocol}
\label{app:protocol-readouts}

Cached CorrCLIP has a mean of 49.22\% and a worst-target value of 26.96\% on the native compact targets (Table~\ref{tab:e1-effectiveness}). With fixed GT, expansion lowers mIoU by 7.56 percentage points on ADE and 3.36 on Context (Table~\ref{tab:fixed-gt-expansion}). On Context-459 at $\tau=0.5$, its $C/N$, $W/N$, and $U/N$ are 41.68\%, 24.45\%, and 33.87\% (Table~\ref{tab:common-context}).

On the full compact validation sets, online CorrCLIP (SAM2-8) has 48.35\% mean mIoU and 25.66\% worst-target mIoU. Its matched-sample latency is 0.1770 s/image (Table~\ref{tab:quality-latency}).

\label{app:supporting-readouts}
Further diagnostics, such as class-frequency splits or stage-level runtime, can be reported in the same format.

\FloatBarrier

\section{Image-Level Case Studies}
\label{app:case-studies}

The case studies extend Figure~\ref{fig:qualitative-comparison} with full scenes and zoomed target regions.

\begingroup
\setlength{\parskip}{2pt}
\setlength{\intextsep}{4pt plus 1pt minus 1pt}
\captionsetup[figure]{font=small,labelfont=normalfont,textfont=normalfont,skip=2pt}

In the Context-459 race-car example, CorrCLIP assigns the label \emph{sidecar} to the highlighted \emph{person}. NACLIP, SAM-AMG+SigLIP, and SCLIP assign the label \emph{helmet}. In the ADE-847 market example, CorrCLIP and SCLIP assign the label \emph{shops} to the \emph{scarf}, while NACLIP assigns \emph{booth} and SAM-AMG+SigLIP assigns \emph{shoe}. These substitutions include objects and scene categories associated with the local visual context.

\vspace{0.2em}
\begin{figure}[!htbp]
\centering
\begin{minipage}{0.95\linewidth}
    \centering
    \includegraphics[
        width=0.9\linewidth,
        height=0.42\textheight,
        keepaspectratio,
    ]{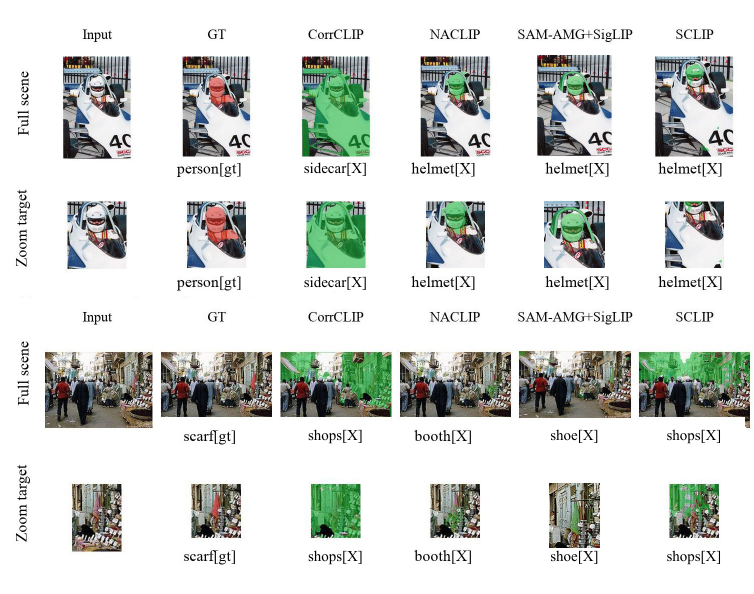}
    \vspace{-0.35em}
    \caption{Label substitutions for a \emph{person} in Context-459 and a \emph{scarf} in ADE-847.}
    \label{fig:case-study-large-vocab-combined}
\end{minipage}
\end{figure}
\vspace{-0.4em}

Figure~\ref{fig:case-study-mismatch-signboard} illustrates segmentation predictions for a \emph{signboard} in ADE-150. CorrCLIP, NACLIP, and SCLIP predict \emph{bar}, and their predicted regions extend across the surrounding wall and shelving. SAM-AMG with SigLIP assigns the label \emph{barrel}.

\vspace{0.2em}
\begin{figure}[!htbp]
\centering
\begin{minipage}{0.95\linewidth}
    \centering
    \includegraphics[
        width=0.88\linewidth,
        height=0.27\textheight,
    ]{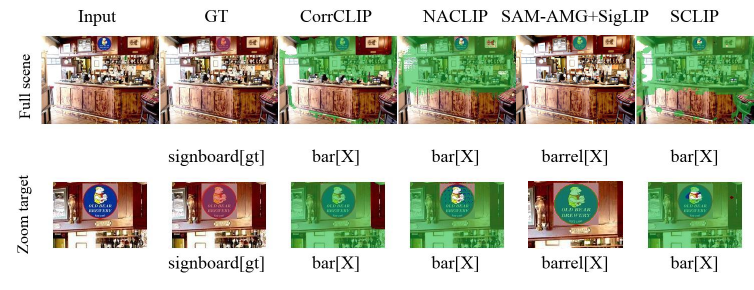}
    \vspace{-0.35em}
    \caption{Label substitutions and spatial spillover around a \emph{signboard} in ADE-150.}
    \label{fig:case-study-mismatch-signboard}
\end{minipage}
\end{figure}
\vspace{-0.4em}

\vspace{0.2em}
\begin{figure}[!htbp]
\centering
\begin{minipage}{0.95\linewidth}
    \centering
    \includegraphics[
        width=0.88\linewidth,
        height=0.25\textheight,
    ]{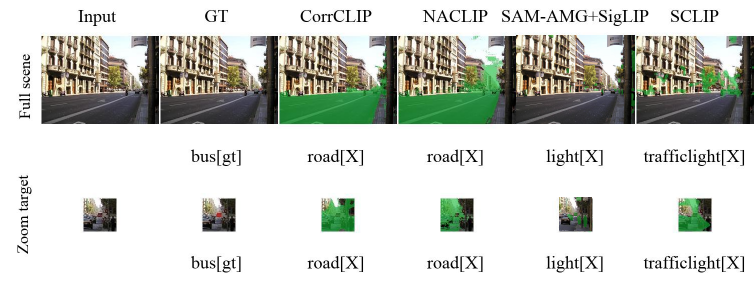}
    \vspace{-0.35em}
    \caption{Qualitative predictions for a 90-pixel ADE-150 \emph{bus}. The predicted labels are \emph{road}, \emph{light}, and \emph{trafficlight}.}
    \label{fig:case-study-small-object-bus}
\end{minipage}
\end{figure}
\vspace{-0.5em}

\endgroup

\section{Efficiency Accounting}
\label{app:efficiency-accounting}

We report online seconds per image separately from offline preprocessing. For an evaluation set of $N$ images, the amortized per-image cost is
\begin{equation}
T_{\mathrm{amortized}}(N)=T_{\mathrm{online}}+\frac{T_{\mathrm{offline}}}{N},
\label{eq:t-amortized}
\end{equation}
with $T_{\mathrm{offline}}=0$ when no offline stage is needed. Memory and model-call counts are reported when available.

\paragraph{Timing overview.} We use the hardware and timing interval in Section~\ref{sec:e4-efficiency}, with five warmup and 25 timed images per compact target (100 timed images per configuration). We use native dtypes with TF32 off and no added autocast. FreeDA uses Torch 1.12.1 and the other rows use Torch 2.12. Cached CorrCLIP uses precomputed masks, while FreeDA uses a prebuilt corpus. The construction times of these artifacts are unavailable and are therefore excluded from the reported latency.

\begin{table}[H]
\centering
\footnotesize
\setlength{\tabcolsep}{6pt}
\renewcommand{\arraystretch}{1.03}
\caption{Recorded latency and peak memory on the balanced 100-image sample.}\label{tab:timing-overview}
\begin{tabular}{
l
r
r
r
>{\raggedright\arraybackslash}p{\dimexpr 0.36\linewidth-2\tabcolsep\relax}}
\toprule
Configuration & Mean (s) & P90 (s) & Peak (GiB) & Scope \\
\midrule
MaskCLIP & 0.0693 & 0.1953 & 0.809 & Overview recipe \\
MaskCLIP-Attn & 0.0092 & 0.0108 & 0.582 & Overview recipe \\
MaskCLIP-Attn-Slide & 0.0836 & 0.1471 & 0.410 & Overview recipe \\
SCLIP & 0.0552 & 0.0926 & 0.818 & Overview recipe \\
NACLIP & 0.1499 & 0.2914 & 10.660 & Overview recipe \\
CLIPtrase & 0.0920 & 0.1091 & 0.775 & Native 336 center crop \\
SC-CLIP & 0.0663 & 0.0802 & 1.056 & Overview recipe \\
ResCLIP & 0.2039 & 0.3463 & 1.907 & VOC-20 \texttt{slide\_crop=224} \\
ProxyCLIP & 0.0530 & 0.0714 & 1.234 & Overview recipe \\
CorrCLIP & 0.0760 & 0.1022 & 1.241 & Cached masks, construction excluded \\
Trident & 0.0676 & 0.0731 & 2.621 & Overview recipe \\
CASS & 1.2857 & 1.6966 & 2.872 & Overview recipe \\
FreeDA & 0.9820 & 1.3567 & 11.630 & After class setup, offline corpus excluded \\
SAM-AMG + CLIP & 3.2258 & 4.1526 & 8.488 & Overview recipe \\
SAM-AMG + SigLIP & 3.4922 & 4.6526 & 9.365 & Overview recipe \\
DINOv2 + SAM + CLIP & 3.2745 & 4.2135 & 8.811 & Timing-specific proposal geometry \\
DINOv2 + SAM + SigLIP & 3.5448 & 4.7026 & 9.694 & Timing-specific proposal geometry \\
CorrCLIP online SAM2-8 & 0.1713 & 0.2003 & 2.548 & Online SAM2-8, separate run \\
\bottomrule
\end{tabular}
\end{table}

\paragraph{Matched quality and latency.} The proposal variants use SAM ViT-H with 32 points per side, predicted-IoU threshold 0.86, stability threshold 0.92, minimum region area 400, and prompt \texttt{a photo of a \{\}}. Naming uses CLIP ViT-L-14-quickgelu/OpenAI or SigLIP ViT-SO400M-14-SigLIP/WebLI. DINOv2-base uses weight 0.35 with aligned RGB and mask transforms. CorrCLIP uses SAM2 Hiera-L with 8 points per side. All variants disable matmul TF32. Only the four proposal variants enable cuDNN TF32.

Table~\ref{tab:quality-latency} reports full-validation mIoU and online latency, with 95\% latency intervals from a dataset-stratified image bootstrap. All 20,000 timed predictions are pixel-wise identical to the corresponding saved full-run predictions.

\begin{table}[H]
\centering
\footnotesize
\setlength{\tabcolsep}{7pt}
\renewcommand{\arraystretch}{1.03}
\caption{Full-validation mIoU and online latency on the 4,000-image matched sample.}\label{tab:quality-latency}
\begin{tabular}{lrrr}
\toprule
Configuration & Mean mIoU (\%) & Online (s) & 95\% CI (s) \\
\midrule
SAM-AMG+CLIP & 26.96 & 3.2454 & [3.2236, 3.2671] \\
SAM-AMG+SigLIP & 30.13 & 3.5138 & [3.4878, 3.5398] \\
DINOv2+SAM+CLIP & 25.23 & 3.2937 & [3.2712, 3.3159] \\
DINOv2+SAM+SigLIP & 28.43 & 3.5662 & [3.5396, 3.5927] \\
CorrCLIP online SAM2-8 & 48.35 & 0.1770 & [0.1763, 0.1776] \\
\bottomrule
\end{tabular}
\end{table}

\endgroup

\end{document}